\pdfoutput=1
\PassOptionsToPackage{hyphens}{url}
\documentclass[11pt,a4paper,onecolumn]{googledeepmind}

\usepackage{mathtools,multirow,makecell,placeins,flafter,float,fontawesome5}
\usepackage[skins,breakable]{tcolorbox}
\usepackage{listings}
\usepackage[numbers,sort&compress]{natbib}

\definecolor{ewmblue}{HTML}{244D6B}
\colorlet{blue}{ewmblue}
\colorlet{brandnavy}{ewmblue}
\definecolor{brandblue}{HTML}{2B5B84}
\definecolor{brandteal}{HTML}{0F766E}
\definecolor{brandcoral}{HTML}{C85A32}
\definecolor{softbg}{HTML}{F4F7FA}
\definecolor{tealbg}{HTML}{F0FDFA}
\definecolor{coralbg}{HTML}{FFF7ED}
\definecolor{tblhead}{HTML}{EAF0F6}
\definecolor{tblstripe}{HTML}{F8FAFC}
\definecolor{mutedgray}{HTML}{5A6A7A}
\definecolor{rulegray}{HTML}{CBD5E1}
\definecolor{codebg}{HTML}{F8FAFC}
\definecolor{codekw}{HTML}{1D4ED8}
\definecolor{codecm}{HTML}{64748B}
\definecolor{codestr}{HTML}{0F766E}

\renewcommand{\titlefont}{\color{ewmblue}\normalfont\bfseries\fontsize{15.6}{19.5}\selectfont}
\renewcommand{\headingfont}{\color{ewmblue}\normalfont\bfseries\fontsize{13}{14}\selectfont}
\renewcommand{\absfont}{\normalfont\fontsize{10}{12}\selectfont}
\hypersetup{
  colorlinks=true,
  allcolors=ewmblue,
  pdftitle={Return to the Rules: Black-Box LLMs Synthesizing Self-Evolving White-Box Decision Strategies on AI-Esport Bench},
  pdfauthor={Chuyu Ma, Shangzhe Ning, Weiyu Ma, Zikang Li, Xinyu Cui, Jian Zhao}
}

\makeatletter

\renewcommand{\abscontent}{%
  \noindent\parbox{\dimexpr\linewidth}{\absfont \theabstract}%
  \@ifundefined{@keywords}{}{%
    \vskip0.75em\noindent{\fontsize{9.5}{11.5}\selectfont\textbf{\color{ewmblue}Keywords:}\enspace\color{mutedgray}\@keywords}}%
}
\renewcommand{\maketitle}{\bgroup\setlength{\parindent}{0pt}
  \begin{flushleft}
    {\raggedright \titlefont \@title\par}%
    \vskip9pt
    {\raggedright \@author\par}
    \vskip12pt%
  \end{flushleft}
  \egroup
  {\abscontent}%
  \thispagestyle{firststyle}
}
\makeatother

\setlist[itemize]{leftmargin=1.4em,itemsep=2pt,topsep=3pt}
\setlist[enumerate]{leftmargin=1.6em,itemsep=2pt,topsep=3pt}

\renewcommand{\footrule}{\textcolor{black}{\DefaultFootRule}}
\fancypagestyle{firststyle}{
  \fancyhf{}
  \fancyhead[L]{\headerfont ZGCA AI Game Technical Report}
  \fancyhead[R]{\headerfont December 2026}
  \fancyfoot[L]{\footerfont Project website: \href{https://zgca-ai-game.cn/}{zgca-ai-game.cn}}
  \fancyfoot[R]{\footerfont\thepage}

}

\newcolumntype{L}[1]{>{\raggedright\arraybackslash}p{#1}}
\newcolumntype{C}[1]{>{\centering\arraybackslash}p{#1}}
\newcolumntype{R}[1]{>{\raggedleft\arraybackslash}p{#1}}
\newcolumntype{Y}{>{\raggedright\arraybackslash}X}

\newtcolorbox{takeawaybox}[1][Key Takeaway]{
  colback=tealbg,
  colframe=brandteal,
  boxrule=0.7pt,
  leftrule=3pt,
  arc=2pt,
  left=8pt,right=8pt,top=6pt,bottom=6pt,
  fonttitle=\small\sffamily\bfseries\color{brandteal},
  title={#1},
  coltitle=brandteal,
  attach title to upper={\quad},
  before skip=8pt,after skip=8pt
}

\newtcolorbox{promptbox}[1][Minimal-Guidance Prompt Structure]{
  colback=softbg,
  colframe=brandnavy,
  boxrule=0.6pt,
  leftrule=3pt,
  arc=2pt,
  left=8pt,right=8pt,top=6pt,bottom=6pt,
  fonttitle=\small\sffamily\bfseries\color{white},
  colbacktitle=brandnavy,
  title={#1},
  before skip=8pt,after skip=8pt
}

\newtcolorbox{auditbox}[1][White-Box Forensic Code Audit]{
  colback=coralbg,
  colframe=brandcoral,
  boxrule=0.6pt,
  leftrule=3pt,
  arc=2pt,
  left=8pt,right=8pt,top=6pt,bottom=6pt,
  fonttitle=\small\sffamily\bfseries\color{white},
  colbacktitle=brandcoral,
  title={#1},
  before skip=8pt,after skip=8pt
}

\lstdefinestyle{whiteboxpy}{
  language=Python,
  backgroundcolor=\color{codebg},
  basicstyle=\ttfamily\scriptsize\color{black},
  keywordstyle=\bfseries\color{codekw},
  commentstyle=\itshape\color{codecm},
  stringstyle=\color{codestr},
  frame=single,
  rulecolor=\color{rulegray},
  frameround=tttt,
  breaklines=true,
  columns=fullflexible,
  keepspaces=true,
  showstringspaces=false,
  xleftmargin=4pt,
  xrightmargin=4pt,
  aboveskip=4pt,
  belowskip=4pt
}

\title{Return to the Rules: Black-Box LLMs Synthesizing Self-Evolving\\White-Box Decision Strategies on AI-Esport Bench}

\author[1,2,$\dagger$]{Chuyu Ma}
\author[3,$\dagger$]{Shangzhe Ning}
\author[$\dagger$]{Weiyu Ma}
\author[1,4,$\dagger$]{Zikang Li}
\author[5]{Xinyu Cui}
\author[1,6,*]{Jian Zhao}
\affil[1]{Beijing Zhongguancun Academy}
\affil[2]{Tianjin University}
\affil[3]{University of Science and Technology of China}
\affil[4]{Beijing University of Posts and Telecommunications}
\affil[5]{Institute of Automation, Chinese Academy of Sciences}
\affil[6]{Zhongguancun Institute of Artificial Intelligence}
\makeatletter
\g@addto@macro\@author{\par\vskip3pt{\Affilfont\color{mutedgray}$^{\dagger}$Equal contribution.\quad $^{*}$Corresponding author.\quad Website: \href{https://zgca-ai-game.cn/}{zgca-ai-game.cn}}\par}
\makeatother
\date{}

\begin{document}

\begin{abstract}
Deep reinforcement learning produces strong game players that are hard to audit or repair, while hand-written rules are inspectable yet bounded by manual authoring complexity. We study \textbf{Return to the Rules} as an offline decision-optimization paradigm in program space: building on pretrained priors, a coding agent writes, tests, and evolves a standalone rule policy through local practice and log inspection, then freezes the code for real-time play with zero LLM calls. \textbf{AI-Esport Bench} evaluates submitted policies in direct relative competition across seven games in four genres and 124,568 matches, avoiding the ceiling saturation of static benchmarks and pushing evaluation beyond fixed-specification coding tasks such as SWE-bench. GPT-6.3 Astra ranks first in all seven games it entered, with development-stage wins against Hokoff DRL agents and a 353-line \textit{Honor of Kings} policy executing 600 official matches at zero online API cost. Joint code and action-log audits expose silent zero-exception defects such as 80,640 empty-board finishes and identify four failure modes where valid code still loses: semantic grounding, priority ordering, cross-rule coupling, and evidence-driven iteration. Finally, replaying 16 \textit{Battlegrounds} policies against a shared reference table (\textbf{Base-H}) reverses 12 of 64 cross-cohort comparisons, including both cohort champions. Together, offline code-space optimization, white-box auditing, and calibrated relative arenas chart an inspectable, non-saturating path for complex decision-making. Policies, prompts, and replays are available at \href{https://zgca-ai-game.cn/}{zgca-ai-game.cn}.
\end{abstract}


\maketitle

\vspace{-2pt}
\begin{center}\small\color{ewmblue}
\href{https://zgca-ai-game.cn/#/projects/code2arena}{\faTrophy\enspace Leaderboards}
\qquad
\href{https://zgca-ai-game.cn/#/projects/code2arena?tab=videos}{\faPlayCircle\enspace Replays}
\qquad
\href{https://zgca-ai-game.cn/#/projects/code2arena?tab=resources}{\faIcon{file-code}\enspace Policies \& Prompts}
\end{center}
\vspace{-6pt}

\begin{figure}[!htbp]
  \centering
  \includegraphics[width=\textwidth]{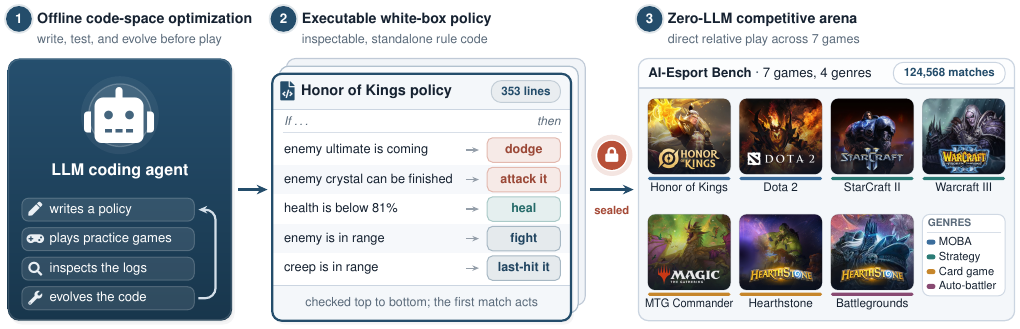}
  \caption{\textbf{AI-Esport Bench at a glance.} Coding agents write and evolve standalone rule policies offline, and the frozen code then plays seven games without any LLM calls. The rules shown are paraphrased, in source order, from GPT-6.3 Astra's \textit{Honor of Kings} policy.}
  \label{fig:cover}
\end{figure}

\section{Introduction}
\label{sec:intro}

Deep reinforcement learning (DRL) has defeated world champions in \textit{Dota 2}~\citep{openai2019dota2}, reached Grandmaster level in \textit{StarCraft II}~\citep{vinyals2019alphastar}, and beaten professional teams in \textit{Honor of Kings}~\citep{ye2020fullmoba}. Yet when a neural policy fails, it is hard to point to the decision that caused the failure, and repairing it usually means retraining. Systems that cannot tolerate errors, such as industrial control, therefore still run on rules and behavior trees~\citep{colledanchise2018bt,iovino2022btsurvey}; these can be read and patched, but people must write and maintain every branch by hand. Querying a large language model (LLM) at every step~\citep{costarelli2024gamebench,zhang2025videogamebench} brings flexible reasoning without task-specific training, yet per-step model inference is too slow and costly for real-time play.

\begin{figure}[!htb]
  \centering
  \includegraphics[width=\textwidth]{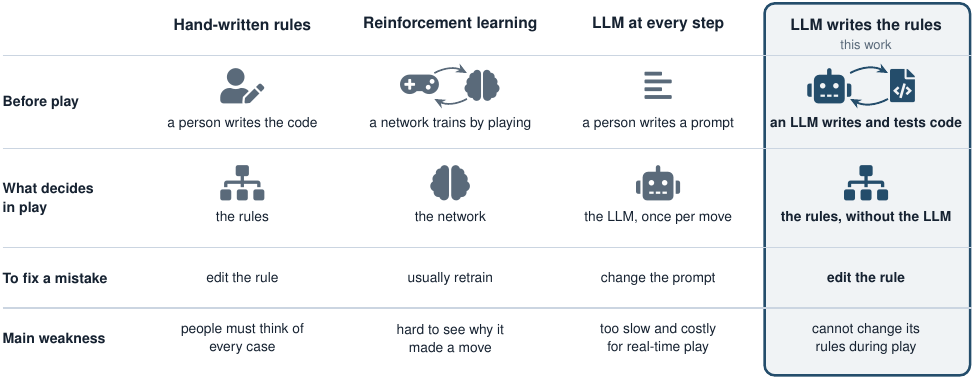}
  \caption{\textbf{Four ways to build a game-playing policy.} Return to the Rules keeps standalone rule execution while replacing manual authoring with offline LLM code synthesis and revision.}
  \label{fig:paradigms}
\end{figure}

\textbf{Return to the Rules} combines the strengths of these options by framing policy construction as an \emph{offline decision-optimization paradigm in program space} (Figure~\ref{fig:paradigms}). Foundation-model pretraining front-loads large-scale search into reusable priors over code and decision logic; on top of those priors, a black-box coding agent performs \emph{iterative, execution-grounded optimization directly in discrete program space}: it writes a readable policy, tests it in local practice, inspects execution traces and outcomes, and evolves explicit branches, thresholds, and state trackers diff by diff without updating model weights. Every revision is a code diff that people can review. We refer to this autonomous pre-play and cross-round code evolution as \emph{self-evolving} synthesis; once development finishes, each evaluated version is frozen to run in real time with zero LLM calls. We first tried this in 2023 on small \textit{StarCraft} combat tasks~\citep{deng2024smacr1}; building on that direction and recent studies of coding agents in games~\citep{yang2026codeclash,huang2026compiledagency,zhao2026coding4games,yang2026heuristic}, we ask here how well it holds up across full competitive games, what failures become visible when code and action logs are audited together, and how relative rankings respond to the opponent pool.

Competitive games provide an ideal proving ground that pushes coding-agent evaluation beyond static, fixed-spec engineering tasks into dynamic, multi-horizon decision-making. First, unlike fixed-task benchmarks whose absolute scores quickly saturate as frontier models improve and turn compressed score differences into noisy misreadings, \emph{direct relative competition} continuously raises the bar as stronger entrants arrive, while naturally exposing the opponent-pool dependence that shared anchoring resolves. Second, competitive games cleanly separate \emph{interface legality} from \emph{strategic validity} in \emph{closed-loop} play: a policy can satisfy every API constraint without raising an error yet lose nearly every match as early branching mistakes compound across states and opponent responses. Third, real-time structured state-action interfaces, repeatable execution, and complete action logs mirror real-world decision stacks closely enough to trace every outcome back to source code.

To study these questions, we present \textbf{AI-Esport Bench} (Figure~\ref{fig:cover}) with four main contributions:
\begin{itemize}
  \item \textbf{A multi-genre relative benchmark for LLM-written policies (Section~\ref{sec:benchmark}).}
    \textbf{AI-Esport Bench} evaluates off-the-shelf coding agents in direct competition across \textbf{7 games in 4 genres} and \textbf{124,568 matches}, spanning native esports engines and rules simulators in which agents evolve policies offline and standalone code plays without LLM calls.
  \item \textbf{Cross-game leadership, relative separation, and capability gaps (Section~\ref{sec:results}).}
    \textbf{GPT-6.3 Astra} ranks first in all 7 games it entered, with undefeated sweeps in \textit{Dota 2} (18/18), \textit{StarCraft II} (54/54), and \textit{Warcraft III} (16/16 so far). In \textit{Honor of Kings}, direct head-to-head play separates the top two (\textbf{66--34}) even where both nearly saturate against weaker peers, and development logs record occasional wins for both against Hokoff DRL up to Level~7, yet \textbf{9 of 16} \textit{Battlegrounds} policies still score below the all-bot heuristic baseline.
  \item \textbf{White-box auditing of silent failures and offline code evolution (Section~\ref{sec:audit}).}
    Joint code and action-log auditing turns opaque score collapses into traceable logic defects, exposing \textbf{zero-exception failures} such as a missing board-placement step behind \textbf{80,640 empty-board finishes} across two \textit{Battlegrounds} runs and a tier-lock early-return bug behind \textbf{2,886 empty-board outcomes} on Ambassador Faelin. Practice logs and multi-round diffs further show that more tested versions and larger rewrites do not reliably improve performance.
  \item \textbf{Base-H fixed-anchor calibration for relative multiplayer evaluation (Section~\ref{sec:methodology}).}
    Because pure relative scores depend on the co-table opponent pool, \textbf{Base-H} re-evaluates 16 \textit{Battlegrounds} policies from two separate cohorts against a shared reference table using \textbf{nearly 90\% fewer games} per cohort than full lobbies, preserving 55 of 56 within-cohort orderings while reversing \textbf{12 of 64} cross-cohort comparisons, including both cohort champions.
\end{itemize}

\section{Related Work}
\label{sec:related}

\textbf{Deep reinforcement learning in games.} DRL agents have beaten the world champions in \textit{Dota 2}~\citep{openai2019dota2} and reached Grandmaster level in \textit{StarCraft II}~\citep{vinyals2019alphastar}, and similar methods have been applied to \textit{Honor of Kings}~\citep{ye2020mobacontrol,ye2020fullmoba} and card games~\citep{zha2021douzero}. Open environments made such games available for research, including \textit{StarCraft II}~\citep{vinyals2017sc2,samvelyan2019smac} and \textit{Honor of Kings}~\citep{wei2022hokarena,qu2023hokoff}. The resulting policies are strong, but they need long training and are hard to inspect. We use the Hokoff agents~\citep{qu2023hokoff} as practice opponents.

\textbf{LLMs as players.} LLMs have been used to play \textit{Minecraft}~\citep{wang2023voyager}, \textit{StarCraft II}~\citep{ma2023textstarcraft}, \textit{Civilization}~\citep{qi2024civrealm}, and \textit{Pok\'emon}~\citep{hu2024pokellmon}. Many benchmarks compare models this way~\citep{costarelli2024gamebench,paglieri2025balrog,hu2025lmgame,park2025orak,tang2025dsgbench,guertler2025textarena,zhang2025videogamebench,doerschuk2026gamearena}. The model is usually queried throughout the game, and slow responses are a major limit in real-time play~\citep{zhang2025videogamebench}. In our setting, the model has finished its work before the match starts.

\textbf{Readable policies.} Behavior trees are widely used in game AI and robotics~\citep{colledanchise2018bt,iovino2022btsurvey}. To avoid writing them by hand, earlier work searched for programs in a small language~\citep{verma2018pirl,trivedi2021leaps}, turned neural policies into decision trees or tree programs~\citep{bastani2018viper,kohler2024interpreter}, or synthesized scripts for real-time strategy games~\citep{marino2021programmatic,moraes2023choosing,moraes2025innatecoder}. LLMs can write such programs in ordinary code. Building on program search with LLMs~\citep{romera2023funsearch,novikov2025alphaevolve}, recent systems write and refine code policies for control tasks~\citep{guo2026codecontrol}, \textit{Atari}~\citep{kuang2025generative}, \textit{StarCraft} combat~\citep{deng2024smacr1}, \textit{Catan}~\citep{belle2025hexmachina}, multi-player games~\citep{lv2025policyevolve,hennes2026csro}, and general game playing~\citep{li2026modular}. Most of them place the model inside a designed search loop. We study off-the-shelf coding agents, which decide for themselves how to practice and what to change. Relatedly, \citet{weng2026learning_beyond_gradients} frames execution-feedback program revision as Heuristic Learning over a Heuristic System combining policy code, state detectors, tests, and revision history; we study this paradigm in direct multi-agent competition across diverse game engines rather than single-agent environment solving alone.

\textbf{LLMs that write robot code.} Robotics has followed a similar path. SayCan uses an LLM to choose among learned skills~\citep{ahn2022saycan}, while Code as Policies and ProgPrompt let it write the control program~\citep{liang2022cap,singh2022progprompt}. Others generate behavior trees~\citep{ao2024btplanner,izzo2024btgenbot} or reward functions that a learner or optimizer then uses~\citep{ma2023eureka,yu2023l2r,ma2024dreureka}. Vision-language-action models take the opposite route and map images and instructions directly to actions~\citep{brohan2023rt2,kim2024openvla}. With stronger coding agents, robot code is again an active topic: agents now rewrite controllers after each trial~\citep{kumar2026aor,sygkounas2026memento}, build reusable tools~\citep{ge2026urai}, and learn from real-world practice~\citep{wei2026acecap}. CaP-X and SEAR benchmark this ability~\citep{fu2026capx,wang2026sear}, and a safety study finds that such agents often hit obstacles they were told to avoid~\citep{xu2026safecoding}. We share the view that a policy should be code that people can read and fix. Games add opponents that also improve, and they allow far more test runs than physical robots.

\textbf{Competitions between coding agents.} SWE-bench tests coding agents on fixed repository issues~\citep{jimenez2024swebench}. ProxyWar, CodeClash, and CATArena instead let the generated programs compete~\citep{peng2026proxywar,yang2026codeclash,fu2026catarena}. Closest to our work are Compiled Agency~\citep{huang2026compiledagency}, Coding4Games~\citep{zhao2026coding4games}, and AAArena~\citep{yang2026heuristic}, in which an agent develops a game-playing program that then runs without the model (Table~\ref{tab:related}). Building on this direction, we add direct head-to-head tournaments across seven games spanning native commercial esports engines and multi-player simulators, a code-level audit of silent zero-exception failures, and a controlled test of whether multi-player scores from different cohorts can be compared. Our \textit{Battlegrounds} environment builds on the \textit{TavernGym} simulator from AutoTavern~\citep{ma2026autotavern}, which is not a contribution of this report.

\textbf{Evaluation against other agents.} In multi-player games, a score depends on the opponents. Prior work ranks agents from the full table of match results~\citep{balduzzi2018reeval,omidshafiei2019alpharank} or tests them with held-out partners and opponents~\citep{leibo2021meltingpot}. Base-H is a simple version of the second idea: every policy faces the same fixed reference bots on a shared table.

\begin{table}[!htb]
\centering
\caption{\textbf{Related benchmarks.} ``In play'' states what chooses the actions during a test. Sizes are those reported by each paper.}
\label{tab:related}
\small
\setlength{\tabcolsep}{5pt}
\begin{tabularx}{\textwidth}{L{4.1cm} L{3.6cm} L{2.2cm} Y}
\toprule
\rowcolor{tblhead} \textbf{Benchmark} & \textbf{Tasks} & \textbf{In play} & \textbf{Compared with} \\
\midrule
VideoGameBench~\citep{zhang2025videogamebench} & 10 video games & VLM & game completion \\
\rowcolor{tblstripe} Orak~\citep{park2025orak} & 12 video games & LLM & leaderboards and LLM battles \\
Game Arena~\citep{doerschuk2026gamearena} & chess, poker, \textit{Werewolf} & LLM & other LLMs \\
\midrule
\rowcolor{tblstripe} CaP-X~\citep{fu2026capx} & robot manipulation & agent's code & levels of human-made tools \\
SEAR~\citep{wang2026sear} & 330 simulated, 5 real tasks & code or agent & controls for extra attempts \\
\midrule
\rowcolor{tblstripe} CodeClash~\citep{yang2026codeclash} & 6 code arenas & agent's code & other agents' code \\
CATArena~\citep{fu2026catarena} & iterative game arenas & agent's code & other agents' code \\
\rowcolor{tblstripe} Compiled Agency~\citep{huang2026compiledagency} & 17 games & agent's code & held-out game instances \\
Coding4Games~\citep{zhao2026coding4games} & 15 video games & agent's code & GUI agents and a human player \\
\rowcolor{tblstripe} AAArena~\citep{yang2026heuristic} & 12 games & agent's code & 1,920 human programs \\
\midrule
\textbf{AI-Esport Bench (ours)} & \textbf{7 games, 4 genres} & \textbf{agent's code} & \textbf{other agents' code, then a fixed reference table (Base-H)} \\
\bottomrule
\end{tabularx}
\end{table}

\section{AI-Esport Bench}
\label{sec:benchmark}

\subsection{Protocol}

\begin{figure}[!htb]
  \centering
  \includegraphics[width=\textwidth]{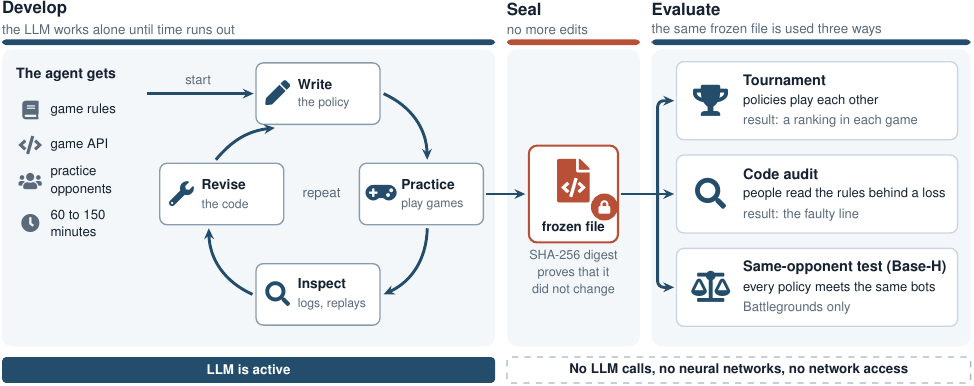}
  \caption{\textbf{A policy can change during development and is frozen for evaluation.} The LLM writes, practices, inspects, and revises until its time runs out. The final file is identified by its SHA-256 digest and is then used without further edits. The \textit{Hearthstone} trial is the one exception: its policies were not sealed.}
  \label{fig:paradigm}
\end{figure}

An \emph{entrant} is a model together with its coding tool, such as Codex or Claude Code. It receives the game rules, an SDK, local practice opponents, and a fixed time budget, and then works alone (Figure~\ref{fig:paradigm}). No human gives tactical advice during development. Once time is up, the code is sealed on official tracks, and matches run without LLM calls, neural networks, or network access. Every match-up is repeated with sides, seats, or heroes swapped. Formally, given budget $B_g$, the coding agent searches over executable programs $\pi \in \Pi_g$ to maximize expected evaluation performance $\max_{\pi \in \Pi_g} J_g(\pi; \mathcal{Q}_{\text{eval}})$ (Appendix~\ref{app:protocol}). Local practice outcomes provide an imperfect proxy for this objective because development and evaluation opponents can differ.

Conditions are not identical across games. \textit{Honor of Kings} and \textit{MTG Commander} allow web research during development, while \textit{Dota 2}, \textit{StarCraft II}, and \textit{Battlegrounds} do not. The \textit{Dota 2}, \textit{StarCraft II}, and \textit{MTG Commander} prompts also contain brief strategic hints (Appendix~\ref{app:access}).

\subsection{Seven Games}

\begin{figure}[!htb]
  \centering
  \includegraphics[width=\textwidth]{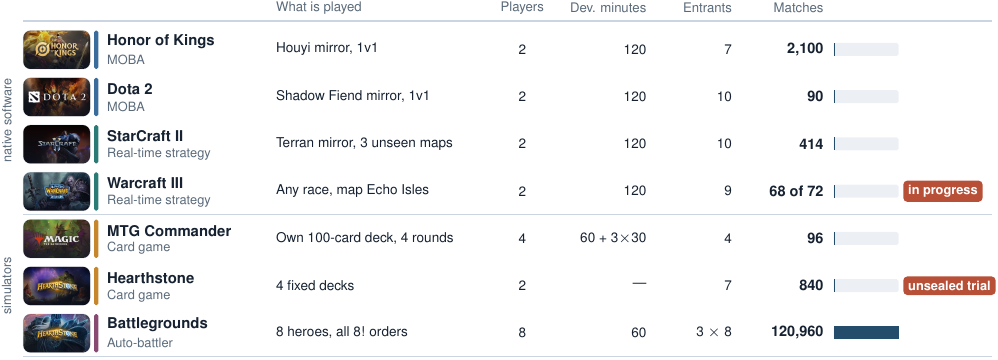}
  \caption{\textbf{The seven games.} Bars show the number of matches; \textit{Battlegrounds} supplies almost all of them. A dash means that no budget is reported. Appendix Table~\ref{tab:envs} lists engines, languages, scoring, and how sides are balanced.}
  \label{fig:atlas}
\end{figure}

Figure~\ref{fig:atlas} lists the games. Four run the native game software. The other three run on simulators or rules engines and supply 97.9\% of all matches, so the total match count mostly reflects simulator play. Five games are official evaluations, \textit{Warcraft III} is still in progress (68 of 72 matches), and \textit{Hearthstone} S1 is an unsealed trial. \textit{Battlegrounds} was run three times with eight systems each: group R1, group R2 with eight other systems, and R3, which repeats the R2 systems with a revised prompt.

We keep each game's own score and do not average across games. We evaluate one development trajectory per entrant and condition, so a rank describes the submitted policy rather than a model's multi-run average (Appendix~\ref{app:protocol}).

\section{Results}
\label{sec:results}

\subsection{One System Leads Every Game}

\begin{figure}[!htb]
  \centering
  \includegraphics[width=\textwidth]{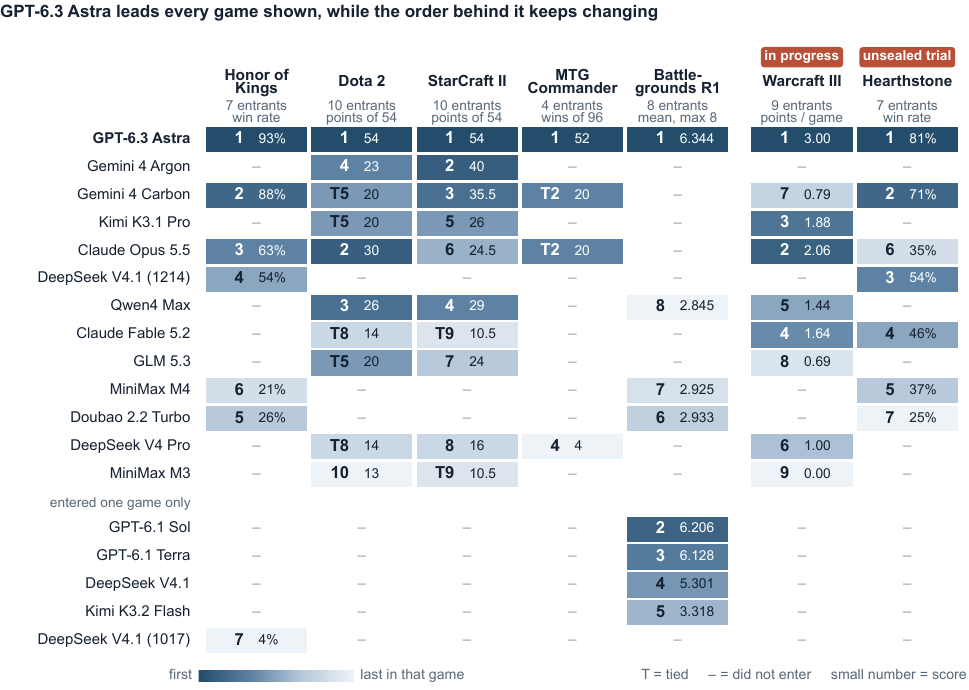}
  \caption{\textbf{Every entrant's rank and score.} Darker cells are better ranks relative to the number of entrants. The last two columns are not final results. Systems below the gap entered one game only. Reasoning-effort variants of Claude Fable 5.2 and Gemini 4 Carbon share a row, and two further \textit{Battlegrounds} groups are in Appendix~\ref{app:meta}.}
  \label{fig:rank_matrix}
\end{figure}

GPT-6.3 Astra ranks first in all seven games it entered (Figure~\ref{fig:rank_matrix}). It won every match in \textit{Dota 2} (18 of 18), \textit{StarCraft II} (54 of 54), and \textit{Warcraft III} (16 of 16 so far). The ranks behind it shift from game to game: Gemini 4 Carbon ranges from second to seventh, and Claude Opus 5.5 from second to sixth. Mid-table rankings shift across genres because each game changes both low-level action grounding, from button-conditioned legal target slots in \textit{Honor of Kings} to dynamic nearby-unit indices in \textit{Dota 2}, and the signal-to-noise ratio of local practice feedback, where deterministic combat traces isolate targeting bugs quickly while stochastic \textit{Battlegrounds} lobbies require multi-seed comparisons.

\begin{figure}[!htb]
  \centering
  \includegraphics[width=\textwidth]{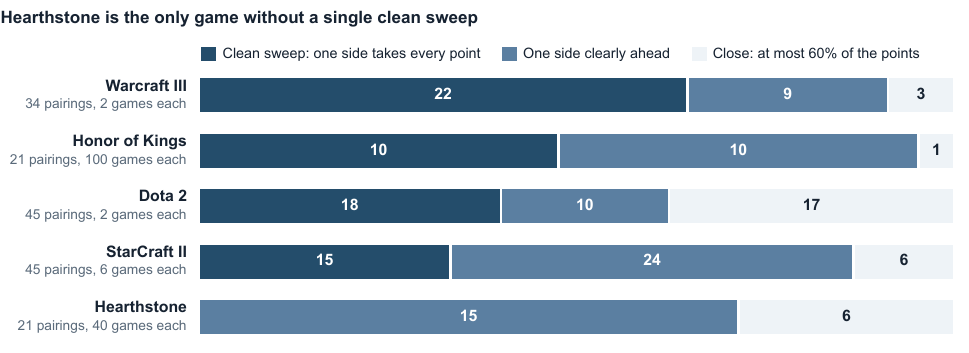}
  \caption{\textbf{How one-sided the pairings are.} Each bar splits all pairings of a game by the share of points that the stronger side took; a draw counts as half. \textit{MTG Commander} and \textit{Battlegrounds} are not played in pairs, and \textit{StarCraft II} counts the 270 games of its main ladder. Figure~\ref{fig:matrices} gives every single result.}
  \label{fig:margins}
\end{figure}

Margins depend on the game (Figure~\ref{fig:margins}). In \textit{Honor of Kings}, 10 of 21 pairings end 100--0. Across all 21 pairings, direct head-to-head and common-opponent orderings agree in 20 of 21 pairs; the sole exception is the top two, where Astra and Carbon both win about 99\% against the other five entrants yet split 66--34 head-to-head, illustrating how direct relative play separates leaders beyond saturation. In \textit{Hearthstone}, where luck matters more, no pairing is a clean sweep, and Astra beats second-placed Carbon in only 57.5\% of their games. The policies are also fast: in \textit{MTG Commander}, mean decision time is 1.16--5.64\,ms.

\subsection{Emergent Tactics in 353 Lines of Rules}
\label{sec:rl_case_study}

The \textit{Honor of Kings} practice kit includes Hokoff, a ladder of DRL agents from Level~0 to Level~7~\citep{qu2023hokoff}. During development, only two entrants ever beat one: Astra won 9 of 99 games and Carbon 8 of 50, both including a win at Level~7. The other five entrants lost all 90 of theirs. Practice logs point to self-directed curriculum exposure: entrants chose practice opponents freely, and Astra and Carbon ran 82 and 30 practice games against upper Hokoff levels (L4--L7), whereas four of the five winless entrants never tested above L3. These counts mix early drafts with later versions, and the final policies have not yet been tested against Hokoff, so they show that such wins are possible, not that the policies are stronger than DRL.

\begin{figure}[!htb]
  \centering
  \includegraphics[width=\textwidth]{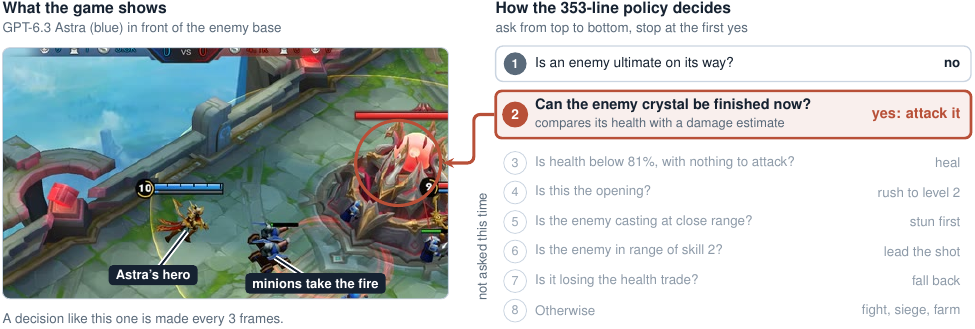}
  \caption{\textbf{Inside GPT-6.3 Astra's 353-line \textit{Honor of Kings} policy.} The policy asks its questions in a fixed order and acts on the first ``yes''. Left: a frame from a sealed match. Right: selected rules in source order, answered by us for this kind of frame; they are not copied from the action log.}
  \label{fig:whitebox_vs_rl}
\end{figure}

Astra's policy is a list of rules checked from top to bottom (Figure~\ref{fig:whitebox_vs_rl}). It dodges when it sees the enemy's casting animation, leads its shots by the enemy's tracked velocity, and commits to a stateful 60-frame crystal rush once the crystal's remaining health falls within its estimated damage budget; runner-up Carbon similarly synthesizes an explicit time-to-kill combat gate before engaging. None of this was in the prompt. This also highlights the deployment payoff of Return to the Rules: tens of millions of heavily cached offline tokens amortize once into a 353-line standalone file that then executes all 600 official tournament matches with zero online LLM calls (Appendix~\ref{app:dev}). Not all of the file is easy to read, however: many thresholds are bare numbers without comments, and the action tags carry most of the explanation (code in Appendix~\ref{app:hok}).

\subsection{Where the Policies Fall Short}

\begin{figure}[!htb]
  \centering
  \includegraphics[width=\textwidth]{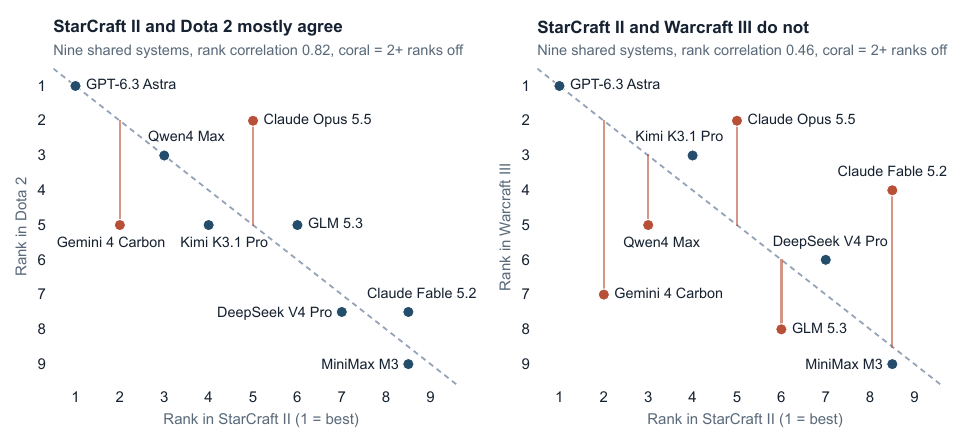}
  \caption{\textbf{Rank agreement varies across game ecosystems.} Ranks among the nine systems that entered all three games; tied systems share the average rank. Coral lines show how far a system is from having the same rank in both games. \textit{Warcraft III} is ordered by points per game.}
  \label{fig:cross_game}
\end{figure}

\begin{itemize}
  \item \textbf{Long plans.} In \textit{Hearthstone}, systems win 55--57\% of games with three straightforward decks but 31.9\% with Quest Mage, which needs spells sequenced over many turns (ranging from 70.0\% for Astra to 3.3\% for MiniMax M4; Appendix Table~\ref{tab:hs_decks}), a gap that persists even inside Quest Mage mirror matches because current plays depend on multi-turn spell sequencing.
  \item \textbf{Closing out games.} Draws make up 40.0\% of \textit{Dota 2} (600\,s without a second death or mid-tower fall), 19.1\% of \textit{Warcraft III} (30 continuous minutes of inactivity), and 18.1\% of \textit{StarCraft II} (step-limit stalemates) matches, while Astra records zero draws across all three.
  \item \textbf{Baseline gap.} Under Base-H, 9 of 16 \textit{Battlegrounds} policies score below the 4.500 all-bot heuristic baseline (six above and one equal; Appendix Figure~\ref{fig:baseh_standings}). Archived R1 source code illustrates how rule interaction limits performance: on Ambassador Faelin, whose discovered minions stay tier-locked until the tavern reaches their tier, Astra and Sol verify tier readiness before selling a board minion to free space, whereas Kimi scores locked hand minions when deciding to sell without checking the tier lock.
  \item \textbf{Cross-game rank agreement.} For the nine systems that entered all three games, ranks in \textit{Dota 2} and \textit{StarCraft II}, both played in Python, agree well ($\rho=0.816$), while \textit{Dota 2} and \textit{Warcraft III} remain moderately correlated ($\rho=0.698$) and \textit{StarCraft II} versus \textit{Warcraft III}, played in JASS, reshuffles the middle of the table ($\rho=0.460$; Figure~\ref{fig:cross_game}), exemplified by Opus sweeping Carbon from both spawns in \textit{Dota 2} and \textit{Warcraft III} while Carbon leads their \textit{StarCraft II} series.
\end{itemize}

\section{Code Audit}
\label{sec:audit}

Because every submission is standalone source code paired with practice and match logs, auditing these artifacts directly exposes both where iterative rule editing fails silently and how development habits relate to tournament outcomes.

\subsection{Silent Bugs Become Visible}

\begin{figure}[!htb]
  \centering
  \includegraphics[width=\textwidth]{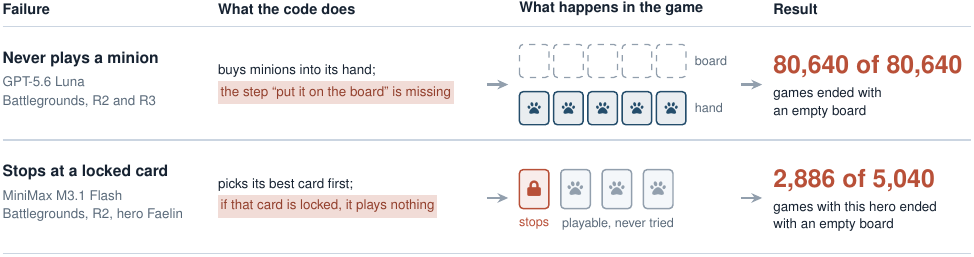}
  \caption{\textbf{Two small mistakes with large effects.} None of them raised an error. Both cases are documented in Appendix~\ref{app:audit}. R1--R3 are the three \textit{Battlegrounds} groups.}
  \label{fig:failures}
\end{figure}

The most damaging bugs never raised an error. Win rates show that something is wrong; code and action logs show what (Figure~\ref{fig:failures}). GPT-5.6 Luna bought minions but never placed them, and finished all 80,640 of its \textit{Battlegrounds} games with an empty board, accounting for nearly all empty-board seats across the three cohorts and systematically raising its opponents' lobby scores (Section~\ref{sec:methodology}). On hero Ambassador Faelin, R2 MiniMax M3.1 Flash returned early whenever its top-scored hand card was tier-locked, leaving 2,886 of 5,040 games with an empty board despite legal lower-tier plays. Other policies ignore information that the game gives them: 14 of 22 pick the same side in at least 99\% of matched wagers, though R1 GPT-6.1 Terra bets left 100\% of the time yet averages 5.93 on Barov. Appendix~\ref{app:audit} documents each case.

\subsection{Good Statistics Can Hide a Bad Plan}

\begin{figure}[!htb]
  \centering
  \includegraphics[width=\textwidth]{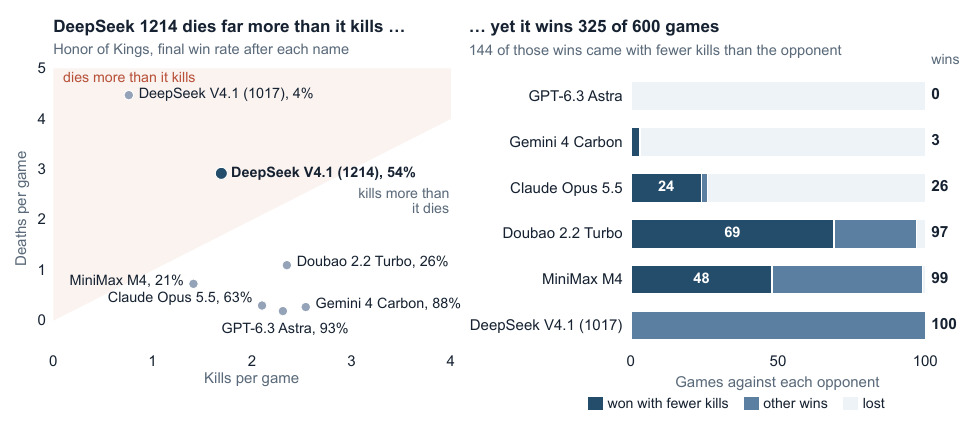}
  \caption{\textbf{Kills do not decide \textit{Honor of Kings}.} Left: average kills and deaths of all seven policies. Right: DeepSeek V4.1 Flash (1214) against each opponent, 100 games each. Its 144 wins with fewer kills account for over 75\% of all such wins (Table~\ref{tab:hok_mech}).}
  \label{fig:hok_behavior}
\end{figure}

In \textit{Honor of Kings}, Doubao 2.2 Turbo deals the most hero damage of all entrants (34,696) yet wins only 26.2\% of its games and takes the longest to close out victories. DeepSeek V4.1 Flash (1214) shows the opposite profile: it averages more deaths than kills yet wins 54.2\% of its games (Figure~\ref{fig:hok_behavior}). Source inspection explains the divergence. Doubao's priority tree suffers from objective starvation: hero skills and pursuit preempt farming, and any nearby enemy minion triggers approaching a creep before tower attacks are evaluated. DeepSeek V4.1 Flash (1214) reverses that priority by taking safe structure attacks ahead of ordinary minion damage once immediate last-hits are checked; in their opening side-swapped round, for instance, DeepSeek wins both games against Doubao with zero hero kills (0 versus 3 in each game) and finishes both with its own crystal at full health, taking 97 of 100 games overall (69 with fewer kills). That plan beats mid-ranked opponents and collapses against the top two.

\subsection{How Policies Improve}
\label{sec:synthesis_dynamics}

\begin{figure}[!htb]
  \centering
  \includegraphics[width=\textwidth]{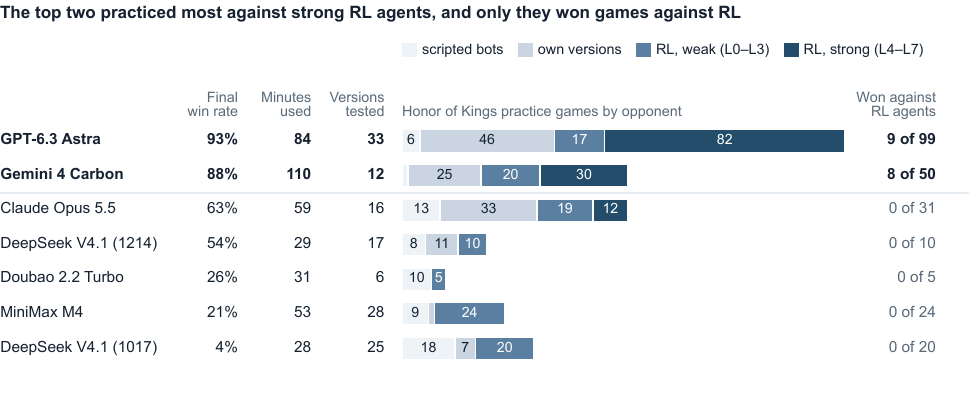}
  \caption{\textbf{Practice in \textit{Honor of Kings}, sorted by final win rate.} Bars split 429 practice games by opponent. RL agents are the Hokoff ladder, from the weakest (L0) to the strongest (L7). The budget was 120 minutes.}
  \label{fig:synthesis}
\end{figure}

\textbf{Within a session.} The two entrants that beat Hokoff agents also practiced most against its higher levels (Figure~\ref{fig:synthesis}). Testing more versions did not help by itself: MiniMax M4 tested 28 and finished sixth, while Carbon tested 12 and finished second. Development records highlight sharp differences in how practice trials are used: Kimi K3.2 Flash ran the highest R1 practice count through parameter-variant sweeps over few seeds, whereas GPT-6.3 Astra's R1 notes describe paired 64-seed candidate comparisons, merging hero-specific branches from two overall-tied candidates that won on different heroes, and replaying traces to regression-check action equivalence; by contrast, GPT-5.6 Luna ran only 2 practice games in R2 and 1 in R3. In \textit{Battlegrounds}, systems that practiced on more random seeds tended to score higher ($\rho$ between 0.56 and 0.88 in three groups of eight). These are associations. Stronger systems may simply choose to test more.

\begin{figure}[!htb]
  \centering
  \includegraphics[width=\textwidth]{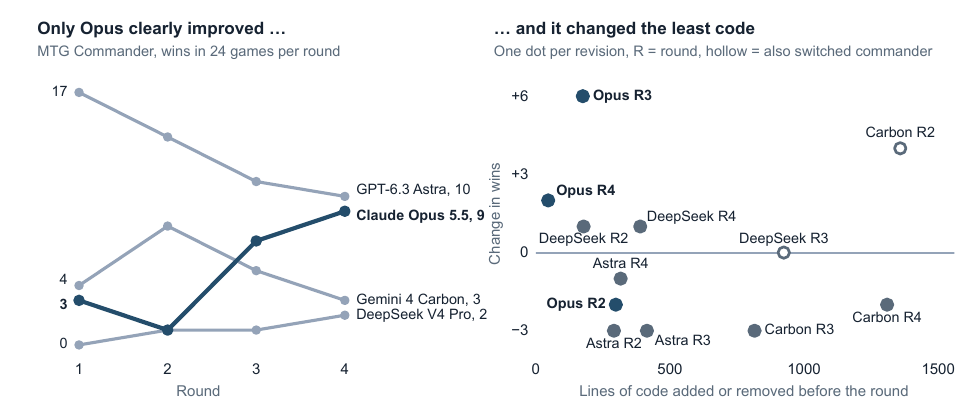}
  \caption{\textbf{Code revisions and wins across four rounds in \textit{MTG Commander}.} Left: wins per round; the four systems share 24 wins. Right: each revision by its size and by the change in wins that followed. An edited line counts as one removal and one addition.}
  \label{fig:edh_rounds}
\end{figure}

\textbf{Between rounds.} \textit{MTG Commander} entrants revised their bots over four rounds, and each revision is a diff that we can measure (Figure~\ref{fig:edh_rounds}). Bigger edits did not guarantee sustained gains. Carbon (Round~2) and DeepSeek (Round~3) switched to Astra's commander (\textit{Doctor Doom}), creating a three-Doom table where Carbon's wins moved from 4 to 8 before declining to 5 and 3 and DeepSeek's Round~3 rewrite ended at 2 wins, whereas Opus kept its \textit{Aesi} ramp deck and rose from 3 to 9 wins with smaller edits and zero forfeits. Diff inspection exposes a concrete code-level arms race: facing three Doom decks in Round~3, Opus added activated-ability hate, yet its counter rule assigned Doom low priority whenever the opponent's library still held more than one card; Carbon and DeepSeek bypassed that guard by activating Doom first and casting instant-speed \textit{Demonic Consultation} on the stack to empty the library before resolution, prompting Opus in Round~4 to patch its lookahead rule to counter Doom activations even against a full library. Because the four entrants share a fixed 24 wins per round as opponents co-evolve, round-to-round win drops do not isolate self-regression from peer gains; clearer evidence of code regression appears in Round~4 forfeit rebounds and in \textit{StarCraft II} P95 overtime, where GLM 5.3 edited its code and fell $-7.5$ points (Appendix~\ref{app:dev}).

\textbf{After a prompt change.} When the \textit{Battlegrounds} prompt was revised to stress using the full hour, two of eight systems scored higher and six lower (Figure~\ref{fig:prompt_change}). The eight scores always add up to 36, so GPT-6 Luna's gain of 3.03 points had to push others down. With one run per condition, we cannot say how much is due to the prompt.

\subsection{From Working Code to Winning Decisions}
\label{sec:difficulty}

Across all seven games, very few submissions fail because the agent cannot write valid code. Almost every policy compiles, obeys the SDK, and executes legally for thousands of frames. What separates a champion from a bottom-ranked or mid-table entrant is whether the agent can translate strategic intent into a coherent, closed-loop program under live opposition. Our audits isolate four places where that translation breaks down: \emph{semantic grounding}, where legal actions silently misfire without an exception (MiniMax M3.1 Flash, GPT-5.6 Luna); \emph{priority ordering}, where aggressive local heuristics starve the actual win condition (Doubao versus DeepSeek 1214); \emph{cross-rule coupling}, where multi-turn plans and constraints must stay consistent across distant branches and stack responses (Quest Mage, Ambassador Faelin, \textit{MTG Commander}); and \emph{evidence-driven iteration}, where noisy multi-agent feedback rewards disciplined paired testing over blind rewriting (Astra's 64-seed regression and branch merging versus Kimi's sweeps and GLM's overtime collapse).

This decomposition also explains why pretrained priors and offline iteration act as a gate and multiplier rather than substitutes. Without strong base priors for code structure and self-verification, extra iterations spin in place (MiniMax M4 tested 28 versions and Kimi ran 2,242 practice games without closing the gap); once an agent clears that floor, disciplined iteration turns weak early drafts into contenders (Opus climbing from 3 to 9 wins across four \textit{MTG Commander} rounds, and GPT-6 Luna gaining $+3.03$ points from R2 to R3). Benchmarking first drafts against final frozen policies to measure that split directly is a clear priority for future work. More broadly, these four failure modes explain why static, fixed-specification coding benchmarks such as SWE-bench~\citep{jimenez2024swebench} cannot capture this regime: resolving isolated repository issues checks whether code satisfies a known specification, whereas competitive games offer no ground-truth oracle for a winning strategy, only closed-loop outcomes that expose whether strategic reasoning survives compilation into executable rules.

\section{Evaluation Reliability}
\label{sec:methodology}

Direct relative competition breaks the ceiling saturation of static benchmarks, yet couples every participant's score to the strength and reliability of the rest of the table. Turning a relative tournament into a leaderboard comparable across cohorts therefore requires explicit calibration.

\subsection{Scores Depend on Who Else Is at the Table}

\begin{figure}[!htb]
  \centering
  \includegraphics[width=\textwidth]{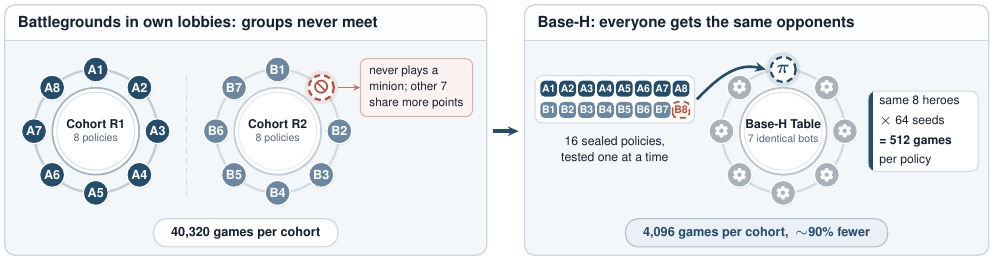}\\[8pt]
  \includegraphics[width=\textwidth]{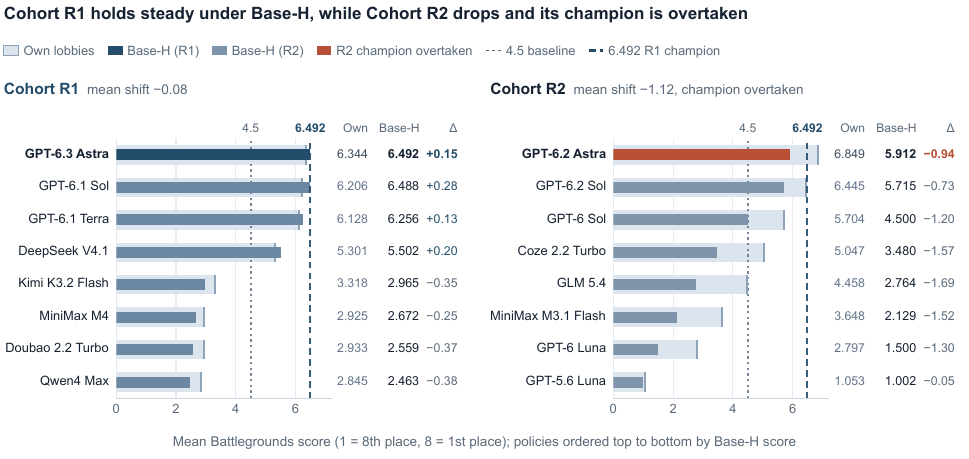}
  \caption{\textbf{Scores change when everyone meets the same opponents.} Top: in its own lobbies, a system's score depends on the seven others; in Base-H, every policy meets the same seven bots. Bottom: mean \textit{Battlegrounds} score (1 to 8) of each policy in its own lobbies and under Base-H. The dashed line repeats the R1 champion for comparison.}
  \label{fig:baseh}
\end{figure}

Eight \textit{Battlegrounds} players ordinarily share 36 points, so one broken policy raises the combined score of the remaining seven players. That makes scores from different groups incomparable. \textbf{Base-H} fixes this by giving every policy the same table: seven identical bots, eight heroes, and 64 seeds (Figure~\ref{fig:baseh}, top).

Within a group, Base-H preserves 55 of 56 within-cohort comparisons ($\rho=0.976$ and $1.000$) with nearly 90\% fewer games. Across groups, it reverses 12 of 64 comparisons, all favoring R1, and 11 of those have confidence intervals that exclude zero (Figure~\ref{fig:baseh}, bottom). The reason is that group R2 was weaker, so its members gained points from one another: under Base-H they lose 1.1 points on average, and group R1 loses 0.1. Because placement score equals $1 + \sum_{j \ne i} \mathbf{1}\{p_i < p_j\}$, a broken empty-board seat gives almost no gain to a top policy that already beats it every game, while inflating weaker rivals and altering combat survival across the table. Consequently, subtracting a uniform cohort-mean shift ($-0.1$ for R1, $-1.1$ for R2) cannot replace Base-H: a uniform shift would still leave R2's GLM 5.4 ahead of R1's Kimi K3.2 Flash, whereas measured Base-H play reverses their order. Even the two champions swap. GPT-6.2 Astra had the higher raw score, but GPT-6.3 Astra leads by 0.580 points under Base-H (95\% CI $[0.289, 0.871]$). Over half of that champion swap comes from two timing-sensitive heroes, Ambassador Faelin (which skips turn~1 and tier-locks discovered minions until the tavern upgrades) and Sindragosa (which discounts minions in a smaller auto-freezing shop), directly separating multi-turn economy and upgrade timing under a stronger table. Base-H has its own limit, since its bot was available to entrants during development.

\subsection{Three Traps in Large Tournaments}

\begin{figure}[!htb]
  \centering
  \includegraphics[width=0.80\textwidth]{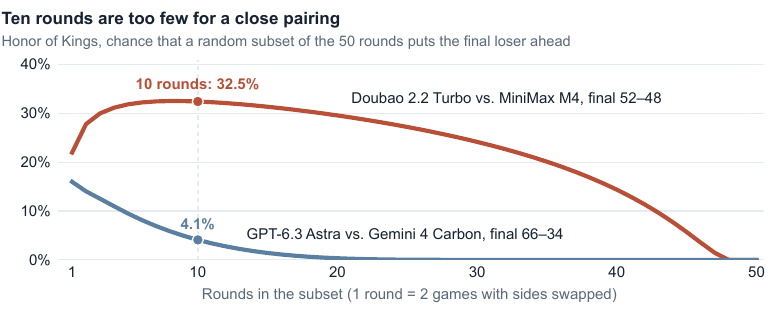}
  \caption{\textbf{A short schedule can reverse the 50-round leader.} Exact probability that the side that is behind after all 50 rounds is ahead in a random subset of them. Both pairings are among the four closest in \textit{Honor of Kings} (Table~\ref{tab:hypergeom}).}
  \label{fig:schedule}
\end{figure}

\begin{itemize}
  \item \textbf{Too few games.} For the closest \textit{Honor of Kings} pairing (52--48), a 10-round schedule would reverse the 50-round leader 32.5\% of the time (Figure~\ref{fig:schedule}).
  \item \textbf{Too many draws.} In \textit{Dota 2}, 36 of 90 games end in draws, and 17 of 45 two-game pairings finish tied (13 double-draws and 4 split 1--1 pairs; Figure~\ref{fig:margins}).
  \item \textbf{One extreme game.} A single minion with 279,788,924 health raises the R3 average of final-board stats to 82.2\% above R1 (subtracting its HP contribution drops the raw-mean gap to 7.6\%), while the median differs by 0.7\% (Figure~\ref{fig:extreme}).
\end{itemize}
We therefore recommend reporting medians or trimmed means next to raw averages for unbounded auxiliary telemetry such as board stats.

\section{Discussion}
\label{sec:discussion}

\textbf{Toward structured code-space optimization.} Our 60 to 150 minute trials show that offline code synthesis already produces strong real-time rules, while exposing the limits of largely serial trial-and-error. As \citet{weng2026learning_beyond_gradients} observes, scaling rule policies is bounded less by expressivity than by coupling complexity, a constraint amplified in multi-agent play where local edits interact with opponents' responses (for example, Carbon's Round~4 \textit{MTG Commander} lock-removal rule must verify whether destroying a shared lock on \textit{Doctor Doom} can be exploited immediately before freeing a rival's \textit{Doctor Doom}). Pushing Return to the Rules further points to a structured three-part optimization loop: \textbf{(1)~front-loaded foundation priors} that seed capable rule structures without training neural weights from scratch; \textbf{(2)~high-concurrency rollouts with automated side-case retrieval}, enabling targeted branch repair from concrete failure replays rather than relying on noisy scalar rewards alone; and \textbf{(3)~historical failure regression and adversarial policy-pool iteration}, building on population-based and code-space response-oracle frameworks~\citep{lv2025policyevolve,hennes2026csro} to curb catastrophic forgetting and brittle overfitting.

\textbf{Open-ended relative benchmarking and calibration.} This optimization loop pairs naturally with relative evaluation. Static, fixed-task benchmarks inevitably face ceiling saturation as frontier models improve, compressing scores into tiny gaps that obscure true progress. Moving from fixed-specification coding tasks into dynamic multi-agent arenas directly tests whether an agent can connect strategic reasoning to coupled executable rules under live opponent adaptation (Section~\ref{sec:difficulty}). A relative arena populated by archived, frozen policies avoids static ceilings: stronger entrants continuously raise the bar, while historical submissions double as an evolving adversarial regression pool. Combined with shared calibration anchors such as Base-H and robust summary statistics, relative benchmarking stays both informative and comparable across generations.

\textbf{Beyond games.} Where errors are costly, a policy must be traceable and repairable as well as strong. Using a black-box model to \emph{find} a strategy and readable code to \emph{run} it separates these two concerns. Today's policies have roughly 200 to 2,000 lines. We expect much larger ones, built from modules that can be tested and reviewed one diff at a time. Whether this carries over to driving or industrial control remains to be shown.

\begin{samepage}
\textbf{Limitations.}
\begin{itemize}
  \item \textbf{Model and tool are tested together.} We cannot separate a model's skill from that of its coding tool.
  \item \textbf{One run per entrant.} Repeated development runs could change the ranks.
  \item \textbf{No final test against DRL.} All wins over Hokoff come from development games.
  \item \textbf{Uneven conditions.} Prompts, web access, and engine type differ between games.
  \item \textbf{Narrow scope.} The MOBA and RTS games are 1v1 only, and Base-H uses a single type of bot.
\end{itemize}
\end{samepage}
Next, we plan to test the sealed policies against Hokoff L0--L7, benchmark initial drafts against final frozen policies to isolate base-model priors from iterative gains, repeat development runs, patch single bugs to measure their causal effect, and expand Base-H to a more varied pool of fixed reference opponents.

\textbf{Conclusion.} LLM coding agents can now optimize readable rule-based policies offline that play full competitive games in real time without LLM calls. On AI-Esport Bench, GPT-6.3 Astra ranks first in all seven games it entered, white-box code and action logs expose silent zero-exception failures, and Base-H demonstrates how shared calibration anchors keep relative multi-player evaluation comparable across cohorts. Together, offline code-space optimization, non-saturating relative arenas, code-level auditing, and fixed-anchor calibration chart a practical path for building and evaluating reliable decision-making systems.

\FloatBarrier
\bibliographystyle{unsrtnat}
\bibliography{references}

\clearpage
\appendix
\section{Public Links, Engine Specs, Naming, and Full Standings}
\label{app:meta}

\paragraph{Public Portal and Artifacts.}
All leaderboards, replays, prompts, development CSVs, and frozen policies are publicly hosted at \href{https://zgca-ai-game.cn/#/projects/code2arena}{AI-Esport Bench Overview} and the \href{https://tavern.zgca-ai-game.cn/}{Battlegrounds Dedicated Portal}, with per-environment pages for \href{https://zgca-ai-game.cn/#/projects/code2arena/houyi/main}{Honor of Kings}, \href{https://zgca-ai-game.cn/#/projects/code2arena/dota2-1v1/r1}{Dota 2}, \href{https://zgca-ai-game.cn/#/projects/code2arena/sc2-bench/r3}{StarCraft II}, \href{https://zgca-ai-game.cn/#/projects/code2arena/warcraft3-bench/r2}{Warcraft III}, \href{https://zgca-ai-game.cn/#/projects/code2arena/hearthstone/cn37-r12}{Hearthstone}, \href{https://zgca-ai-game.cn/#/projects/code2arena/cricket-arena-edh/r2}{MTG Commander}, and \href{https://zgca-ai-game.cn/#/projects/code2arena/hearthstone-battlegrounds/r4}{Battlegrounds} (verified December 25--28, 2026).

\paragraph{Engine Parameters and Software Attribution.}
\textbf{Honor of Kings:} Fixed Houyi, Flash, and arcana; single-file Python 3.9 acting every 3 frames over a 172-bit legal action mask; 0.9\,s/step, 90\,s CPU/game, 384\,MiB address space. SHA-256 prefixes (12 hex chars) of the 7 sealed submissions: GPT-6.3 Astra \texttt{affd8d6bd137}, Gemini 4 Carbon \texttt{5bbfca2a1426}, Claude Opus 5.5 \texttt{79ff51bf86c4}, DeepSeek V4.1 Flash (1214) \texttt{fade89f105bd}, Doubao 2.2 Turbo \texttt{b20a28fd3f79}, MiniMax M4 \texttt{c10028b17651}, and DeepSeek V4.1 Flash (1017) \texttt{b5baec427744}.
\textbf{Dota 2:} Linux server v7041 at $4\times$ speed; Harbor/Python; first to 2 deaths or first lost mid tower loses, 600\,s draw cap.
\textbf{StarCraft II:} v4.10.0.75689, AI Arena Docker v0.8.0, \texttt{python-sc2}; 1 CPU, 1,024\,MiB RAM, 80,640-step cap; practice map \texttt{TorchesAIE}, unseen test maps \texttt{LastFantasyAIE}, \texttt{PersephoneAIE}, \texttt{PylonAIE}.
\textbf{Warcraft III:} Wine running \textit{The Frozen Throne} 1.27a on \textit{Echo Isles}; native JASS scripting, full fog of war, 4 races, 30-min continuous inactivity draw cap.
\textbf{MTG Commander:} Solo Arcanum Bracket~3 engine maintained by CricketArena Team (32,497-card pool, 27,127 combo checks); offline Python 3.12 read-only sandbox (30\,s CPU, 256\,MiB RAM, 10\,s/step, 8,000-step cap).
\textbf{Hearthstone Battlegrounds:} Built on TavernGym~1.1.0 (maintained by nsz), game patch 37.0.2.256589, WASI stateless Python execution; per-turn action budget scales from 60 (T1) to 120 (T5--T6), $+18$/turn thereafter, capped at 300 from T16 onward.
\textbf{Reproducibility Seeds:} Base-H paired bootstrapping uses NumPy's default generator with seed \texttt{3700256589} (10,000 multinomial draws across 64 seed blocks); seed-budget subsampling uses seed \texttt{20261227}. All aggregate statistics and plots are reproducible without re-executing game engines.

\paragraph{Development-Time Access and Prompt Guidance.}
\label{app:access}
\textbf{Honor of Kings:} public web research permitted; peer directories, code, prompts, and logs off limits; no strategic advice in the prompt.
\textbf{Dota 2:} offline Harbor sandbox; the prompt documents Shadowraze ranges and advises considering windup, tower danger, enemy heroes, and safety before the horn.
\textbf{StarCraft II:} editor-only workspace without shell access; the prompt asks entrants to plan for economy, scouting, production, expansion, combat, and victory.
\textbf{MTG Commander:} public web search and online card documentation permitted; the contestant guide includes short strategic notes on two- versus four-player games and a list of common engine pitfalls; Rounds~2--4 supply prior public results, decklists, and game logs.
\textbf{Hearthstone Battlegrounds:} only the competition's public documents, the entrant's own workspace, and the local judge may be used; the rules document summarizes each hero power.

\begin{table}[!htbp]
\centering
\caption{Overview of the 7 game environments in AI-Esport Bench. The 5 official evaluations comprise 123,660 games (124,568 including trial and in-progress tracks); Base-H (9,216 runs) and the Hearthstone R12 protocol baseline (160 games) are accounted for separately.}
\label{tab:envs}
\scriptsize
\setlength{\tabcolsep}{3.5pt}
\begin{tabularx}{\textwidth}{L{2.75cm} C{1.15cm} C{1.3cm} L{2.2cm} C{1.65cm} C{1.15cm} C{1.2cm} Y}
\toprule
\rowcolor{tblhead} \textbf{Environment} & \textbf{Genre} & \textbf{Status} & \textbf{Runtime / Lang} & \textbf{Budget} & \textbf{Entries} & \textbf{Games} & \textbf{Format \& Symmetry Control} \\
\midrule
Honor of Kings (Houyi) & MOBA 2P & Official & Python 3.9 single-file & 120\,min & 7 & 2,100$^\dagger$ & 21 pairs $\times$ 50 blue/red swaps \\
\rowcolor{tblstripe} Dota 2 (Shadow Fiend) & MOBA 2P & Official & Harbor / Python & 120\,min & 10 & 90 & Radiant/Dire 1 each; 3/1/0 pts \\
StarCraft II (Terran) & RTS 2P & Official & Docker / python-sc2 & 120\,min & 10 & 414$^\ddagger$ & 3 unseen maps swapped; 1/0.5/0 \\
\rowcolor{tblstripe} MTG Commander & TCG 4P & Official & Solo Arcanum / Py & 60+3$\times$30\,m & 4 & 96 & 4 rounds $\times$ $4!$ seat permutations \\
HS Battlegrounds & Auto 8P & Official & WASI / Python & 60\,min & 8/cohort & 120,960 & 3 cohorts $\times$ $8!$ hero permutations \\
\midrule
\rowcolor{tblstripe} Hearthstone CN37 S1 & TCG 2P & Trial$^\S$ & Partial-obs / Python & --- & 7 & 840 & 4 fixed decks; 20 first/second each \\
Warcraft III (Echo Isles) & RTS 2P & In progress & Wine TFT / JASS & 120\,min & 9 & 68/72 & Spawn-swapped; 3/1/0 pts \\
\bottomrule
\end{tabularx}
\par\vspace{5pt}
\parbox{\textwidth}{\scriptsize\color{mutedgray}\textbf{Notes:} $^\dagger$The public portal displays an initial main-event subset; we evaluate the 7 SHA-256 frozen policies across all 21$\times$100 = 2,100 games. $^\ddagger$Original and P95-makeup ladders run 270 games each (126 reused + 144 replayed = 414 unique games). $^\S$Exploratory unsealed trial reported separately from official benchmarks.}
\end{table}

\begin{table}[!htbp]
\centering
\caption{Summary of top-three standings and key diagnostics across all 7 AI-Esport Bench environments. Full tables follow below.}
\label{tab:standings}
\scriptsize
\setlength{\tabcolsep}{3.5pt}
\begin{tabularx}{\textwidth}{L{2.85cm} L{3.15cm} L{3.15cm} L{3.35cm} Y}
\toprule
\rowcolor{tblhead} \textbf{Environment} & \textbf{1st Place} & \textbf{2nd Place} & \textbf{3rd Place} & \textbf{Key Diagnostic} \\
\midrule
Honor of Kings & GPT-6.3 Astra (93.17\%) & Gemini 4 Carbon (88.33\%) & Claude Opus 5.5 (63.17\%) & 21 pairs, 10 clean sweeps \\
\rowcolor{tblstripe} Dota 2 & GPT-6.3 Astra (54 pts) & Claude Opus 5.5 (30 pts) & Qwen4 Max (26 pts) & Draws 36/90 (40.0\%) \\
StarCraft II (Orig.) & GPT-6.3 Astra (54.0 pts) & Gemini 4 Argon (40.0 pts) & Gemini 4 Carbon (35.5 pts) & Draws 49/270 (18.1\%) \\
\rowcolor{tblstripe} Warcraft III$^\ddagger$ & GPT-6.3 Astra (48 pts) & Claude Opus 5.5 (33 pts) & Kimi K3.1 Pro (30 pts) & Draws 13/68 (19.1\%) \\
Hearthstone S1$^\S$ & GPT-6.3 Astra (80.83\%) & Gemini 4 Carbon (70.83\%) & DeepSeek V4.1F (1214) (54.17\%) & First-player 477/840 (56.79\%) \\
\rowcolor{tblstripe} MTG Commander & GPT-6.3 Astra (52 wins) & T2: Claude Opus 5.5 (20)$^\dagger$ & T2: Gemini 4 Carbon (High) (20)$^\dagger$ & Opus: 0 forfeits across 96g \\
Battlegrounds R1 & GPT-6.3 Astra (6.344) & GPT-6.1 Sol (6.206) & GPT-6.1 Terra (6.128) & 13 empty-seat anomalies \\
\rowcolor{tblstripe} Battlegrounds R2 & GPT-6.2 Astra (6.849) & GPT-6.2 Sol (6.445) & GPT-6 Sol (5.704) & 0 seat anomalies \\
Battlegrounds R3 & GPT-6.2 Astra (6.608) & GPT-6 Luna (5.831) & GPT-6.2 Sol (5.676) & 0 seat anomalies \\
\bottomrule
\end{tabularx}
\par\vspace{5pt}
\parbox{\textwidth}{\scriptsize\color{mutedgray}\textbf{Notes:} $^\dagger$Tied at 20 cumulative wins; ordered by mean placement (1.86 vs.\ 2.08). $^\ddagger$In-progress verified total (68/72 games); rank correlation uses points/game. $^\S$Unsealed exploratory trial.}
\end{table}

\begin{table}[!htbp]
\centering
\caption{Model naming normalization mapping original registry shorthands to standardized identifiers used throughout this paper.}
\label{tab:naming}
\scriptsize
\setlength{\tabcolsep}{4pt}
\begin{tabularx}{\textwidth}{L{3.2cm} L{4.2cm} L{3.2cm} Y}
\toprule
\rowcolor{tblhead} \textbf{Registry Shorthand} & \textbf{Standardized Name} & \textbf{Primary Environments} & \textbf{Suffix / Version Note} \\
\midrule
Carbon 4 & Gemini 4 Carbon & HoK, Dota 2, SC2, War3, HS & Default tournament config unless \texttt{(High)} noted \\
\rowcolor{tblstripe} Opus 5.5 & Claude Opus 5.5 & All genres & Flagship reasoning \& coding release \\
Fable 5.2 / Max & Claude Fable 5.2 / Max & HS S1, Dota 2, SC2, War3 & \texttt{Max} indicates reasoning effort \\
\rowcolor{tblstripe} DeepSeek 1214 / 1017 & DeepSeek V4.1 Flash (1214) / (1017) & HoK, HS S1 & Date-stamped releases (Dec 14 / Oct 17) \\
DeepSeek V4 Pro & DeepSeek V4 Pro 0813 & Dota 2, SC2, War3, MTG & Aug 13 date-stamped release \\
\rowcolor{tblstripe} Doubao (CN registry) & Doubao 2.2 Turbo & HoK, HS S1, BG R1 & Unified official English model name \\
Coze 2.2 Turbo & Coze 2.2 Turbo & BG R2, R3 & Cohort B entrant \\
\rowcolor{tblstripe} Cohort B Luna pair & GPT-6 Luna \& GPT-5.6 Luna & BG R2, R3 & Two distinct generations in separate seats \\
\bottomrule
\end{tabularx}
\end{table}

\begin{table}[!htbp]
\centering
\caption{Operational transparency log of historical execution exceptions across environments.}
\label{tab:exceptions}
\scriptsize
\setlength{\tabcolsep}{4pt}
\begin{tabularx}{\textwidth}{L{3.0cm} L{3.5cm} Y}
\toprule
\rowcolor{tblhead} \textbf{Environment} & \textbf{Affected Entries / Scope} & \textbf{Execution Detail \& Treatment} \\
\midrule
Honor of Kings & Main portal vs.\ completed schedule & Portal displays an initial subset; completed to full 2,100 games across the 7 SHA-256 frozen files. \\
\rowcolor{tblstripe} Honor of Kings & Gemini 4 Carbon / DeepSeek 1214 & Carbon resumed after quota pause (110.29\,min total); DeepSeek 1214 received a format-only entry-point wrapper prompt prior to sealing (no tactical guidance). \\
Dota 2 & Claude Opus 5.5 / Gemini pair & Opus granted 676\,s verified disconnect makeup; two Gemini entrants received a non-strategic MCP tool-call syntax snippet. \\
\rowcolor{tblstripe} StarCraft II & Claude Opus 5.5 / P95 ladder & Opus restarted development after request failure; official original and P95 ladders share 126 reused games and replay 144 games (414 unique games). \\
Warcraft III & All 9 entrants & 68/72 matches verified at snapshot; remaining 4 matches exhaustively bounded across all $3^4=81$ outcomes. \\
\rowcolor{tblstripe} Hearthstone S1 & All 7 entrants & Unsealed exploratory trial; reported separately from official benchmarks and the 160-game R12 protocol baseline. \\
Battlegrounds & R1--R3 \& R3 Game \#36,646 & R1 = Cohort A / Prompt A; R2 = Cohort B / Prompt A; R3 = Cohort B / Prompt B. R3 \#36,646 paused for engine pending-choice fix and resumed on original seed; R3 excluded from Base-H. \\
\bottomrule
\end{tabularx}
\end{table}

\begin{table}[!htbp]
\centering
\caption{Complete standings of shared entrants across \textit{Dota 2}, \textit{StarCraft II} (original \& P95 makeup), and \textit{Warcraft III}.}
\label{tab:shared_rts}
\scriptsize
\setlength{\tabcolsep}{3.5pt}
\begin{tabularx}{\textwidth}{L{3.2cm} C{1.8cm} C{2.3cm} C{2.35cm} C{2.9cm} Y}
\toprule
\rowcolor{tblhead} \textbf{Model} & \textbf{Harness} & \textbf{Dota 2 W/D/L (Pts)} & \textbf{SC2 Orig W/D/L (Pts)} & \textbf{SC2 P95 Pts ($\Delta$ / Extra)} & \textbf{War3 W/D/L (Pts/G)} \\
\midrule
GPT-6.3 Astra & Codex & 18/0/0 (54) & 54/0/0 (54.0) & 54.0 \ (0.0 / 0\,s) & 16/0/0 (48/16) \\
\rowcolor{tblstripe} Claude Opus 5.5 & Claude Code & 7/9/2 (30) & 19/11/24 (24.5) & 27.0 \ (+2.5 / 924\,s*) & 10/3/3 (33/16) \\
Qwen4 Max & Claude Code & 5/11/2 (26) & 27/4/23 (29.0) & 29.5 \ (+0.5 / 0\,s) & 6/5/5 (23/16) \\
\rowcolor{tblstripe} Gemini 4 Argon & Antigravity & 6/5/7 (23) & 35/10/9 (40.0) & 40.0 \ (0.0 / 369\,s) & --- \\
Gemini 4 Carbon & Antigravity & 6/2/10 (20) & 32/7/15 (35.5) & 35.0 \ ($-$0.5 / 190\,s) & 2/5/7 (11/14) \\
\rowcolor{tblstripe} GLM 5.3 & Claude Code & 3/11/4 (20) & 21/6/27 (24.0) & 16.5 \ ($-$7.5 / 3,097\,s*) & 2/5/9 (11/16) \\
Kimi K3.1 Pro & Claude Code & 2/14/2 (20) & 18/16/20 (26.0) & 29.0 \ (+3.0 / 58\,s) & 9/3/4 (30/16) \\
\rowcolor{tblstripe} Claude Fable 5.2 & Claude Code & 3/5/10 (14) & 0/21/33 (10.5) & 11.0 \ (+0.5 / 1,914\,s*) & 7/2/5 (23/14) \\
DeepSeek V4 Pro 0813 & Claude Code & 2/8/8 (14) & 8/16/30 (16.0) & 15.5 \ ($-$0.5 / 195\,s) & 3/3/6 (12/12) \\
\rowcolor{tblstripe} MiniMax M3 & Claude Code & 2/7/9 (13) & 7/7/40 (10.5) & 12.5 \ (+2.0 / 64\,s) & 0/0/16 (0/16) \\
\bottomrule
\end{tabularx}
\par\vspace{5pt}
\parbox{\textwidth}{\scriptsize\color{mutedgray}\textbf{Note:} Asterisks (*) mark the three entrants that modified submitted code during P95 overtime.}
\end{table}

\begin{table}[!htbp]
\centering
\caption{\textit{Hearthstone Battlegrounds} policy IDs (P0--P7), three-run (two-cohort) mean scores, and R1 practice/seed coverage.}
\label{tab:bg_mapping}
\scriptsize
\setlength{\tabcolsep}{4pt}
\begin{tabularx}{\textwidth}{C{0.9cm} L{3.0cm} C{1.5cm} C{2.1cm} L{3.0cm} C{1.5cm} Y}
\toprule
\rowcolor{tblhead} \textbf{ID} & \textbf{R1 System (Cohort A)} & \textbf{R1 Mean} & \textbf{R1 Prac / Seeds} & \textbf{R2 \& R3 System (Cohort B)} & \textbf{R2 Mean} & \textbf{R3 Mean} \\
\midrule
P0 & GPT-6.3 Astra & 6.344 & 765 / 361 & GPT-6.2 Astra & 6.849 & 6.608 \\
\rowcolor{tblstripe} P1 & Doubao 2.2 Turbo & 2.933 & 184 / 10 & GPT-6.2 Sol & 6.445 & 5.676 \\
P2 & MiniMax M4 & 2.925 & 185 / 28 & GPT-6 Sol & 5.704 & 4.986 \\
\rowcolor{tblstripe} P3 & DeepSeek V4.1 Flash & 5.301 & 321 / 12 & GPT-6 Luna & 2.797 & 5.831 \\
P4 & GPT-6.1 Terra & 6.128 & 375 / 136 & GPT-5.6 Luna & 1.053 & 1.003 \\
\rowcolor{tblstripe} P5 & Kimi K3.2 Flash & 3.318 & 2,242 / 37 & Coze 2.2 Turbo & 5.047 & 4.419 \\
P6 & GPT-6.1 Sol & 6.206 & 597 / 29 & GLM 5.4 & 4.458 & 3.030 \\
\rowcolor{tblstripe} P7 & Qwen4 Max & 2.845 & 314 / 6 & MiniMax M3.1 Flash & 3.648 & 4.447 \\
\bottomrule
\end{tabularx}
\end{table}

\FloatBarrier
\section{Protocol Details}
\label{app:protocol}

\paragraph{What a Score Estimates.}
To separate sources of uncertainty cleanly, let $r$ index an independent from-scratch development run producing a frozen white-box policy $\pi_{a,g,r} = \mathcal{A}_a(D_g, I_g, B_g; \xi_r)$, where $\xi_r$ captures synthesis randomness (sampling, tool trajectories, local debugging choices). Given an opponent pool and role-assignment distribution $\mathcal{Q}$ and per-game stochasticity $\omega$, the expected performance of a frozen policy $\pi$ is:
\begin{equation}
  J_g(\pi; \mathcal{Q}) \;=\; \mathbb{E}_{(\pi_{-i}, h) \sim \mathcal{Q},\; \omega}\!\left[\, R_g(\pi, \pi_{-i}, h, \omega) \,\right],
  \label{eq:estimand}
\end{equation}
where $\pi_{-i}$ denotes co-table opponents and $h$ denotes game conditions (side, map, hero, or seat). Equation~\eqref{eq:estimand} establishes two methodological principles that guide our entire analysis:
\begin{enumerate}
  \item \textbf{Match count vs.\ synthesis variance:} Running more tournament games shrinks evaluation variance for a fixed $\pi_{a,g,r}$, but estimating the system-level synthesis expectation $\mathbb{E}_{\xi_r}[J_g(\pi_{a,g,r}; \mathcal{Q})]$ requires repeated from-scratch development runs.
  \item \textbf{Opponent-pool dependence:} Changing the opponent pool $\mathcal{Q}$ changes the estimand itself. Raw scores from distinct multi-player cohorts cannot be concatenated into a single leaderboard without a shared reference anchor (Section~\ref{sec:methodology}).
\end{enumerate}

\paragraph{Metrics and Statistical Units.}
We report each environment on its native metric without collapsing heterogeneous genres into an arbitrary composite score: win rate or match points (3/1/0 in \textit{Dota 2} and \textit{Warcraft III}; 1/0.5/0 in \textit{StarCraft II}), cumulative wins and mean placement in 4-player \textit{MTG Commander}, and placement points $9 - p$ alongside 1st-place and Top-4 rates in 8-player \textit{Battlegrounds}. Cross-game rank correlations use tie-averaged Spearman $\rho$ and Kendall $\tau_b$. Side-swapped 2-player games are analyzed as paired rounds, 8-player tables preserve full lobby dependence, cross-game correlations treat each system as one unit, and development-process analyses treat each submission as one unit. All naming follows normalized full model identifiers (Table~\ref{tab:naming}).

\begin{promptbox}[Minimal-Guidance Prompting (Exemplified by Honor of Kings \& StarCraft II)]
\small
Prompts center on operational rules, SDK entry points, resource caps, and local practice commands, and \textbf{no human gives tactical guidance once development starts}. For instance, the shared \textit{Honor of Kings} task prompt (\texttt{prompts/main.txt}; translated from Chinese) instructs:
\begin{quote}\itshape\small
``You are an independent contestant. Write from scratch the strongest standalone Houyi 1v1 decision tree you can. Complete research, coding, practice, post-game review, iteration, and final submission inside your native client\dots\ You receive only this single task, with no human tactical guidance during the match. Only the decision tree runs in official games: no neural networks, networking, cross-game memory, or LLM calls.''
\end{quote}
Similarly, the \textit{StarCraft II} prompt specifies only the \texttt{python-sc2} \texttt{Agent(BotAI)} signature, 128\,KiB source cap, 7,200\,s budget, practice opponents (\texttt{rush}/\texttt{economy} on \texttt{TorchesAIE}), and high-level reminder to ``plan for economy, scouting, production, expansion, combat and victory.'' The prompts are not entirely free of strategic content: the \textit{Dota 2} prompt reminds entrants to consider attack windup and tower danger, and the \textit{MTG Commander} guide notes that ramp, card draw, board wipes, and evasive finishers matter more in four-player games (Appendix~\ref{app:access}). None of the \textit{Honor of Kings} mechanisms analyzed in Section~\ref{sec:rl_case_study} appears in its prompt.
\end{promptbox}

\FloatBarrier
\section{Honor of Kings: Full Matrix, Behavioral Audit, and Resolution}
\label{app:hok}

\begin{figure}[!htbp]
  \centering
  \includegraphics[width=\textwidth]{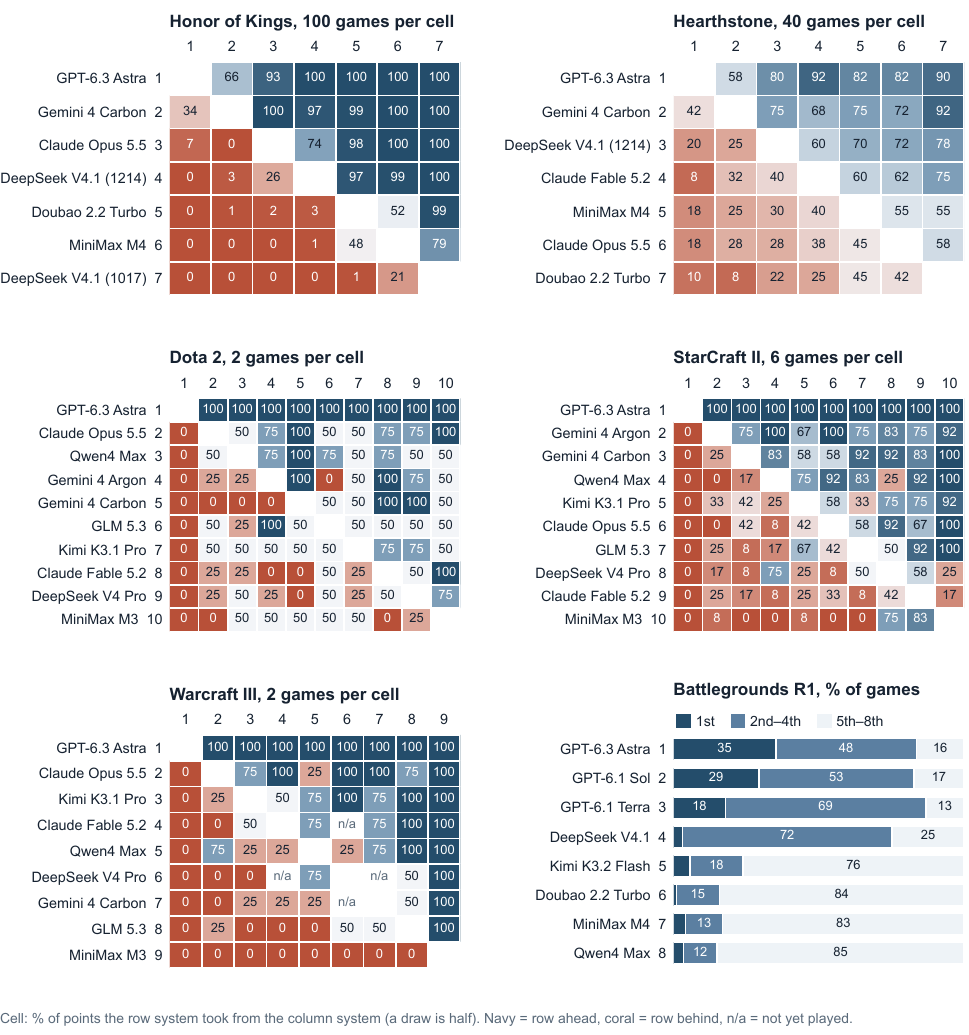}
  \caption{\textbf{All head-to-head results.} Each cell is the share of points (\%) that the row system took from the column system; a draw counts as half. Column numbers repeat the row numbers. Navy means that the row system is ahead, coral that it is behind, and n/a that the pairing has not been played yet. \textit{Battlegrounds} seats eight players, so its panel shows finishing places instead.}
  \label{fig:matrices}
\end{figure}

\begin{table}[!htbp]
\centering
\caption{Behavioral statistics, code size, and audited tactical mechanisms across all 7 frozen \textit{Honor of Kings} policies (2,100 games).}
\label{tab:hok_mech}
\resizebox{\textwidth}{!}{%
\begin{tabular}{l r r r r r r r r r r c c l}
\toprule
\rowcolor{tblhead} \textbf{Model (Version)} & \textbf{LOC} & \textbf{WR} & \textbf{Kills} & \textbf{Deaths} & \textbf{K/D} & \textbf{CS} & \textbf{Gold} & \textbf{Dmg} & \textbf{Win Fr.} & \textbf{LK/0K} & \textbf{Fruit} & \textbf{Rec.} & \textbf{Key Mechanism or Audited Behavior} \\
\midrule
GPT-6.3 Astra (v34) & 353 & 93.17\% & 2.31 & \textbf{0.19} & 12.16 & 31.8 & 4,580 & 27,377 & 4,522 & 13/124 & \checkmark & --- & Cast-anim Flash dodge, velocity lead, budgeted siege \\
\rowcolor{tblstripe} Gemini 4 Carbon (v10) & 987 & 88.33\% & \textbf{2.54} & 0.27 & 9.41 & 26.7 & 4,070 & 27,176 & \textbf{4,257} & 6/82 & \checkmark & --- & Kinematic tracking, symmetric TTK, active shield 11 \\
Claude Opus 5.5 (v7) & 586 & 63.17\% & 2.10 & 0.30 & 7.00 & \textbf{32.0} & \textbf{5,040} & 21,705 & 5,224 & 2/25 & --- & \checkmark & Disciplined last-hitting and recall state machine \\
\rowcolor{tblstripe} DeepSeek V4.1F (1214, v1c) & 394 & 54.17\% & 1.69 & 2.92 & 0.58 & 25.1 & 3,882 & 26,654 & 4,840 & \textbf{144/94} & --- & --- & 16\% retreat threshold, zero-recall tower push \\
Doubao 2.2 Turbo (v5) & 651 & 26.17\% & 2.35 & 1.10 & 2.14 & 24.7 & 4,807 & \textbf{34,696} & 7,571 & 10/2 & --- & \checkmark & Hero-poke priority; slowest objective conversion \\
\rowcolor{tblstripe} MiniMax M4 (v18) & 454 & 21.33\% & 1.41 & 0.73 & 1.93 & 25.2 & 4,435 & 24,225 & 6,710 & 4/4 & \checkmark & --- & Conservative kiting; low finish efficiency \\
DeepSeek V4.1F (1017, v21) & 295 & 3.67\% & 0.76 & \textbf{4.47} & 0.17 & 16.9 & 2,977 & 18,701 & 5,911 & 13/1 & --- & --- & Fragile positioning; highest death rate \\
\bottomrule
\end{tabular}
}
\par\vspace{5pt}
\parbox{\textwidth}{\scriptsize\color{mutedgray}\textbf{Notes:} WR reports each entrant's 600-game win rate across the 21 pairings (2,100 games); per-game and kill-split telemetry columns (Kills--LK/0K) reflect archived tournament telemetry. Fruit = explicit \texttt{cake\_list} ingestion; Rec.\ = recall button 9; LK/0K = lower-kill wins / zero-kill wins (DeepSeek 1214's 94 zero-kill wins include 85 lower-kill and 9 0--0 wins).}
\end{table}

\begin{table}[!htbp]
\centering
\caption{Exact multivariate hypergeometric 10-round subsample stability for the 4 closest \textit{Honor of Kings} pairings.}
\label{tab:hypergeom}
\scriptsize
\setlength{\tabcolsep}{4pt}
\begin{tabularx}{\textwidth}{L{2.7cm} L{2.7cm} C{1.3cm} C{2.0cm} C{1.25cm} C{1.35cm} C{1.1cm} Y}
\toprule
\rowcolor{tblhead} \textbf{Leader} & \textbf{Opponent} & \textbf{100g W/L} & \textbf{2--0 / 1--1 / 0--2} & \textbf{LOO Rev.} & \textbf{Preserved} & \textbf{Tied} & \textbf{Reversed} \\
\midrule
Doubao 2.2 Turbo & MiniMax M4 & 52 / 48 & 13 / 26 / 11 & 11 & 48.08\% & 19.46\% & 32.46\% \\
\rowcolor{tblstripe} GPT-6.3 Astra & Gemini 4 Carbon & 66 / 34 & 24 / 18 / 8 & 8 & 89.91\% & 5.99\% & 4.10\% \\
Claude Opus 5.5 & DeepSeek V4.1F (1214) & 74 / 26 & 26 / 22 / 2 & 2 & 99.54\% & 0.40\% & 0.06\% \\
\rowcolor{tblstripe} MiniMax M4 & DeepSeek V4.1F (1017) & 79 / 21 & 31 / 17 / 2 & 2 & 99.92\% & 0.07\% & 0.01\% \\
\bottomrule
\end{tabularx}
\end{table}

\paragraph{Source Excerpts.}
The box below shows four mechanisms from GPT-6.3 Astra's policy. Comments were added for this paper.

\begin{tcolorbox}[breakable,colback=softbg,colframe=brandnavy,boxrule=0.6pt,leftrule=3pt,arc=2pt,left=8pt,right=8pt,top=6pt,bottom=6pt,
  title={\small\sffamily\bfseries White-Box Anatomy: Excerpts from GPT-6.3 Astra's 353-Line Policy (\texttt{astra-v34/agent.py})},
  colbacktitle=brandnavy,coltitle=white,before skip=6pt,after skip=8pt]
\begin{lstlisting}[style=whiteboxpy]
# (1) Opening Level-2 Rush: prime Skill 1 and focus melee creeps (f < 435)
if opening and d > 8750 and f < 435:
    melee = [v for v in options if v[1].max_hp > 2000 and v[2] < 9800]
    if melee:
        if l[4]: return act('prime', 4, 2)
        t, u, _ = min(melee, key=lambda v: v[1].hp + max(0, v[2]-7700)*1.3)
        return act('melee', 3, t)

# (2) Cast-Animation Reactive Flash Dodge (even when opponent cooldowns are hidden)
if e and e.level >= 4 and e.behav_mode == 11 and d < 16600 and f - self.evade_r > 80:
    self.evade_r = f; k = 1 if x < z else -1; dx, dz = ex - x, ez - z
    self.escape_dir = (k*dz - .15*dx, -k*dx - .15*dz)
    if l[8] and d < 12100 and not (core and life < atk*1.55 and shield):
        return act('dodge arrow', 8, 0, *self.escape_dir)  # Button 8 = Flash perpendicularly

# (3) Kinematic Velocity-Lead Aiming for Ultimate (1.9x lead) & Skill 2
def arrow(rule):
    if e.behav_mode in (4, 10, 11) or hypot(vx, vz) < 180: return act(rule, 6, 1, 0, 0)
    return act(rule, 6, 2, ex - x + 1.9*vx, ez - z + 1.9*vz)

# (4) Respawn-Timer Tracking & Budgeted Core Finish (zero hesitation after securing advantage)
elif f - self.seen <= 12 and ((foe and foe.hp <= 0) or (self.enemy_hp < 1400 and me.moneyCnt - self.gold >= 165)):
    self.respawn = f + 149 + 15 * self.enemy_level
if core and td < 12600 and shield and defended:
    budget = min(4.4*atk, me.hp*.355 + 130*min(3, len(tanks)))
    if life < budget: self.base_rush = f + 60
if core and f < self.base_rush and (tanks or cheap):
    return act('finish base', 3, 7) if ok(3, 7) else toward('commit', tower)
\end{lstlisting}
\end{tcolorbox}

\FloatBarrier
\section{Audit Details}
\label{app:audit}

\begin{table}[!htbp]
\centering
\caption{Taxonomy of silent and structural failure modes exposed by white-box code--action--outcome auditing.}
\label{tab:errors}
\scriptsize
\setlength{\tabcolsep}{3.5pt}
\begin{tabularx}{\textwidth}{L{2.8cm} L{3.1cm} L{5.4cm} Y}
\toprule
\rowcolor{tblhead} \textbf{Failure Mode} & \textbf{Environment \& Representative} & \textbf{Code / Action Root Cause} & \textbf{Observed Impact} \\
\midrule
Locked-card early-return block & BG R2 $\cdot$ MiniMax M3.1 Flash & Top-scored locked Faelin card triggers early return, blocking legal low-tier plays & 2,886/5,040 empty boards (1.70 $\to$ 4.07 in R3) \\
\rowcolor{tblstripe} Missing core action step & BG R2/R3 $\cdot$ GPT-5.6 Luna & Buys minions into hand without play-to-board routine & 80,640 empty-board games (0 exceptions) \\
Single-side wagering collapse & BG R1--R3 $\cdot$ 22 Barov policies & 14/22 pick one side $\ge 99\%$; R3 GPT-6.2 Sol picks left 99.98\% despite scoring branch & Public matchup signals unused \\
\rowcolor{tblstripe} Unused public event API & BG R1--R3 $\cdot$ all 24 policies & 0/24 static AST hits on in-turn public events, triples, and tavern-up broadcasts & Myopic local-board heuristics only \\
Objective drift \& rule forfeits & HoK Doubao / MTG Carbon \& DS & High hero damage, slow win frames / legality errors \& R4 \texttt{ValueError} & Top damage but 26.17\% WR / 4 \& 3 forfeits \\
\bottomrule
\end{tabularx}
\end{table}

\begin{figure}[!htbp]
  \centering
  \includegraphics[width=\textwidth]{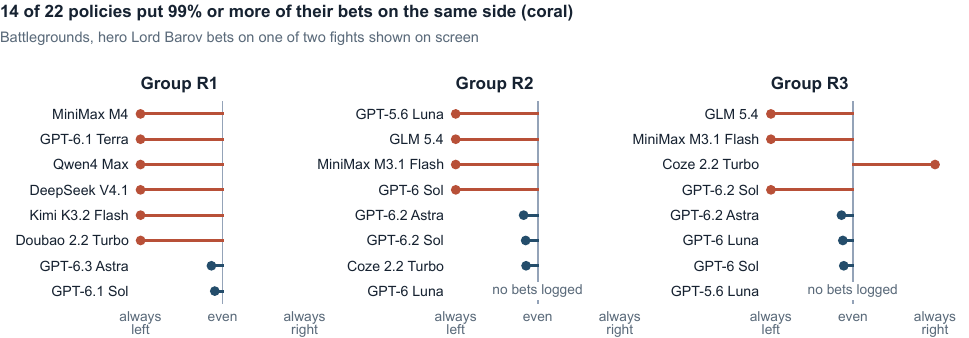}
  \caption{\textbf{Lord Barov bets of all 24 \textit{Battlegrounds} submissions.} A dot at the left end means that a policy always bets on the left-hand fight. Two submissions logged no matched bets.}
  \label{fig:barov}
\end{figure}

\begin{itemize}
  \item \textbf{Missing core action execution:} In \textit{Battlegrounds} R2 and R3, \textbf{GPT-5.6 Luna} buys minions into hand but omits the play-to-board step, finishing all \textbf{80,640 games} (40,320 per cohort) with an empty board (8th-place rate 94.93\% / 99.73\%) and \emph{zero} engine exceptions.
  \item \textbf{Early-return blocking on locked cards:} On hero Ambassador Faelin (whose pre-selected high-tier minions remain locked until the tavern upgrades), R2 \textbf{MiniMax M3.1 Flash} scores hand cards and returns early if the top-scored card is locked, blocking all legal lower-tier plays. This produced 2,886/5,040 empty-board Faelin games (1.72 plays/game, 1.70 avg score). In R3, iterating across all legal candidates eliminated empty boards (45.66 plays/game, 4.07 avg score; we note that other R2$\to$R3 edits also occurred, so the full $+2.37$ gain cannot be attributed solely to this patch without an isolated ablation).
  \item \textbf{Ignored public broadcasts and fixed-side wagering bias:} Static AST string-constant inspection across all 24 \textit{Battlegrounds} submissions finds that recent-combat results and availability fields appear in 10/24 files and last-opponent boards in 8/24, whereas in-turn public events, triple notices, and tavern-tier broadcasts appear in \textbf{0/24}.\footnote{Static string matching cannot detect dynamically constructed dictionary keys, though runtime action traces corroborate the under-utilization of public state.} For hero \textbf{Lord Barov} (wagering on two visible matchups; Figure~\ref{fig:barov}), among the 22 submissions with matched hero-power-to-choice action pairs, \textbf{14/22 select the same side $\ge 99\%$ of the time} (7/22 pick one side 100\%). Remarkably, R1 GPT-6.1 Terra picks left in all 63,427 pairs yet still scores 5.93 on Barov, and R3 GPT-6.2 Sol writes a scoring branch yet still picks left in 23,790 of 23,794 pairs (99.98\%).
  \item \textbf{Rule and runtime forfeits:} In \textit{MTG Commander}, Gemini 4 Carbon (High) recorded 4 forfeits (three in Round~1 from legality violations and one in Round~4 from a runtime \texttt{ValueError}), DeepSeek V4 Pro 0813 recorded 3 forfeits, and GPT-6.3 Astra recorded 1 in Round~4, whereas Claude Opus 5.5 maintained 0 forfeits across all 96 games.
\end{itemize}

\FloatBarrier
\section{Cross-Game Ranks and Development Behavior}
\label{app:dev}

\paragraph{Rank Agreement Between Games.}
Within the shared Python ecosystem, \textit{Dota 2} and \textit{StarCraft II} correlate strongly ($n=10$: $\rho = 0.793$, $p=0.006$; $\tau_b = 0.659$, $p=0.010$; excluding double-sweep champion Astra: $\rho = 0.714$, $p=0.031$). Moving to \textit{Warcraft III}'s legacy JASS ecosystem triggers sharp mid-table reshuffling: across all 81 exact completions of the 4 remaining games, the correlation ordering remains invariant, with \textit{StarCraft II}--\textit{Warcraft III} lowest ($\rho = 0.460$; dropping to $0.228$ without Astra) even though both are RTS titles. Because game mechanics, scripting languages, and coding harnesses (e.g., Gemini 4 Carbon is the sole Antigravity entrant in \textit{Warcraft III}) are coupled, mid-table shifts reflect joint rule-and-harness interactions rather than language syntax alone.

\begin{table}[!htbp]
\centering
\caption{Spearman rank correlations ($\rho$) across the 9 systems shared by \textit{Dota 2}, \textit{StarCraft II} (original), and \textit{Warcraft III} (points/game; excluding Gemini 4 Argon, which did not enter \textit{Warcraft III}, hence \textit{Dota 2} vs.\ \textit{SC2} is 0.816 here vs.\ 0.793 for all ten shared systems), including exhaustive bounds over all $3^4=81$ outcomes for the 4 remaining \textit{Warcraft III} matches.}
\label{tab:corr}
\scriptsize
\setlength{\tabcolsep}{4.5pt}
\begin{tabularx}{\textwidth}{L{3.8cm} C{2.6cm} C{2.8cm} C{2.6cm} Y}
\toprule
\rowcolor{tblhead} \textbf{Environment Pair} & \textbf{9 Shared ($\rho$, $p$)} & \textbf{Excl.\ Astra, 8 ($\rho$, $p$)} & \textbf{81-Outcome Range} & \textbf{Script Ecosystem} \\
\midrule
Dota 2 vs.\ StarCraft II & 0.816 \ ($p=0.007$) & 0.735 \ ($p=0.038$) & 0.816 (fixed) & Python $\leftrightarrow$ Python \\
\rowcolor{tblstripe} Dota 2 vs.\ Warcraft III & 0.698 \ ($p=0.037$) & 0.565 \ ($p=0.145$) & 0.665 -- 0.741 & Python $\leftrightarrow$ JASS \\
StarCraft II vs.\ Warcraft III & 0.460 \ ($p=0.213$) & 0.228 \ ($p=0.588$) & 0.429 -- 0.544 & Python $\leftrightarrow$ JASS \\
\bottomrule
\end{tabularx}
\end{table}

\paragraph{Practice, Overtime, and Token Use.}
Table~\ref{tab:dev_corr} relates development behavior to final scores. In R1, Kimi K3.2 Flash ran 2,242 practice games across 37 seeds and finished fifth (3.318), while champion GPT-6.3 Astra ran 765 games across 361 seeds (6.344); yet runner-up GPT-6.1 Sol covered only 29 seeds (6.206). Reusing seeds for paired comparisons between versions is a legitimate testing method, so a low seed count is not in itself evidence of overfitting. In \textit{StarCraft II} P95 overtime, among the 3 systems that edited code, Claude Opus 5.5 gained $+2.5$\,pts (+924\,s), Claude Fable 5.2 gained $+0.5$\,pts (+1,914\,s), and GLM 5.3 dropped $-7.5$\,pts (+3,097\,s), while unmodified Kimi K3.1 Pro passively gained $+3.0$\,pts purely from opponent shifts. In \textit{MTG Commander} (Table~\ref{tab:edh_logs}), all four systems achieved \textbf{93.7--99.0\% prompt-cache hit rates}; GPT-6.3 Astra's 155.34M cumulative input tokens across 4 rounds comprised 98.8\% cache reads and only 303.6K output tokens. Similarly, in \textit{Honor of Kings}, 99.5\% of GPT-6.3 Astra's 34.29M input tokens (34.13M) were cache reads, producing a 353-line policy that subsequently ran 600 tournament games at zero API cost.

\begin{table}[!htbp]
\centering
\caption{Within-cohort Spearman rank correlations ($\rho$) between offline development indicators and final tournament performance (7 submissions for Honor of Kings and 8 per Battlegrounds cohort; cohorts are not pooled as independent samples).}
\label{tab:dev_corr}
\scriptsize
\setlength{\tabcolsep}{4.5pt}
\begin{tabularx}{\textwidth}{L{3.5cm} C{1.9cm} C{2.2cm} C{2.4cm} C{2.3cm} Y}
\toprule
\rowcolor{tblhead} \textbf{Environment / Cohort} & \textbf{Total Practice} & \textbf{Practice Count $\rho$} & \textbf{Distinct Seeds $\rho$} & \textbf{Tested Versions $\rho$} & \textbf{Seeds $\rho$ (Excl.\ 5.6 Luna)} \\
\midrule
Honor of Kings & 429 & 0.667 & N/A & 0.000 & N/A \\
\rowcolor{tblstripe} Battlegrounds R1 & 4,983 & 0.667 & 0.786 & 0.310 & N/A \\
Battlegrounds R2 & 2,285 & 0.643 & 0.563 & 0.238 & 0.414 \\
\rowcolor{tblstripe} Battlegrounds R3 & 3,949 & 0.738 & 0.881 & 0.599 & 0.821 \\
\bottomrule
\end{tabularx}
\end{table}

\FloatBarrier
\section{Battlegrounds: Base-H Hero Matrix, Residuals, and Human Reference}
\label{app:bg}

\begin{figure}[!htbp]
  \centering
  \includegraphics[width=\textwidth]{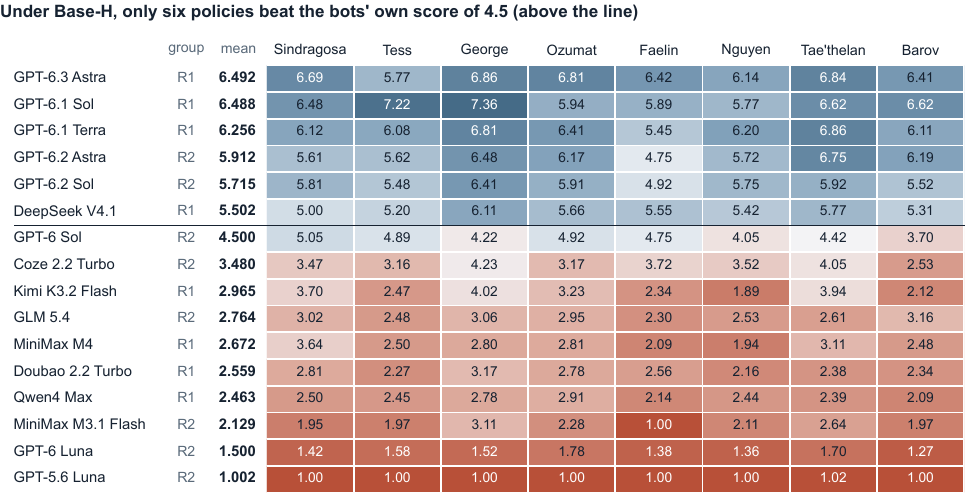}
  \caption{\textbf{Base-H scores of all 16 frozen policies by hero.} 64 unseen seeds per hero, 512 games per policy. A table of eight identical bots scores exactly 4.500. Six policies score higher, GPT-6 Sol matches it, and nine score lower.}
  \label{fig:baseh_standings}
\end{figure}

\paragraph{Hero-Relative Residual Analysis.}
To measure hero-specific specialization beyond overall policy and hero strength in the $8!$ lobbies, we compute the additive residual $S_{mh} - \bar{S}_{m\cdot} - \bar{S}_{\cdot h} + 4.5$, where $S_{mh}$ is model $m$'s mean score on hero $h$, $\bar{S}_{m\cdot}$ is model $m$'s overall mean, $\bar{S}_{\cdot h}$ is hero $h$'s lobby mean, and $4.5$ is the constant-sum theoretical baseline (observed R1 mean deviates by $<0.001$ due to the 13 empty-seat anomalies). For instance, R1 \textbf{GPT-6.1 Sol} exhibits strong positive residuals on Tess Greymane ($+0.426$) and Lord Barov ($+0.506$), corroborated under Base-H where R1 Sol outperforms R1 Astra on Tess (7.22 vs.\ 5.77) while trailing on Ozumat (5.94 vs.\ 6.81).

\begin{table}[!htbp]
\centering
\caption{Final-board total stats across all 322,560 seats per \textit{Battlegrounds} cohort (retaining empty boards).}
\label{tab:robust_stats}
\scriptsize
\setlength{\tabcolsep}{4.5pt}
\begin{tabularx}{\textwidth}{L{1.8cm} C{2.1cm} C{2.3cm} C{2.1cm} C{2.8cm} Y}
\toprule
\rowcolor{tblhead} \textbf{Cohort} & \textbf{Empty-Board Rate} & \textbf{Raw Mean} & \textbf{Median} & \textbf{P99 Winsorized Mean} & \textbf{Two-Sided 10\% Trimmed Mean} \\
\midrule
R1 & 0.002\% & 1,162.92 & 287 & 783.20 & 403.34 \\
\rowcolor{tblstripe} R2 & 13.395\% & 1,027.16 & 188 & 633.50 & 295.06 \\
R3 & 12.500\% & 2,119.14 & 289 & 798.71 & 415.34 \\
\bottomrule
\end{tabularx}
\end{table}

\begin{table}[!htbp]
\centering
\caption{Cross-patch warband scaling reference (8-hero equal weight). Human records are from HS Pulse Season~15 (collected Dec~27, 2026: 79,187 all-rank and 8,596 overlapping top-10\% records); AI data spans 15,120 seed-block sampled TavernGym games (63,899 surviving T12 seats: 570.4 pooled mean, 572.2 hero-equal-weighted mean).}
\label{tab:human_growth}
\scriptsize
\setlength{\tabcolsep}{4.5pt}
\begin{tabularx}{\textwidth}{C{1.6cm} C{2.6cm} C{2.6cm} C{3.0cm} Y}
\toprule
\rowcolor{tblhead} \textbf{Turn} & \textbf{Human All Ranks} & \textbf{Human Top 10\%} & \textbf{Top 10\% vs.\ All Ranks} & \textbf{Simulator AI Stats ($S$)} \\
\midrule
T6 & 75.8 & 77.4 & $+2.2\%$ & 50.4 \\
\rowcolor{tblstripe} T9 & 485.7 & 558.3 & $+15.0\%$ & 164.4 \\
T12 & 3,033.1 & 3,891.2 & $+28.3\%$ & 572.2 \\
\bottomrule
\end{tabularx}
\end{table}

\begin{figure}[!htbp]
  \centering
  \includegraphics[width=0.70\textwidth]{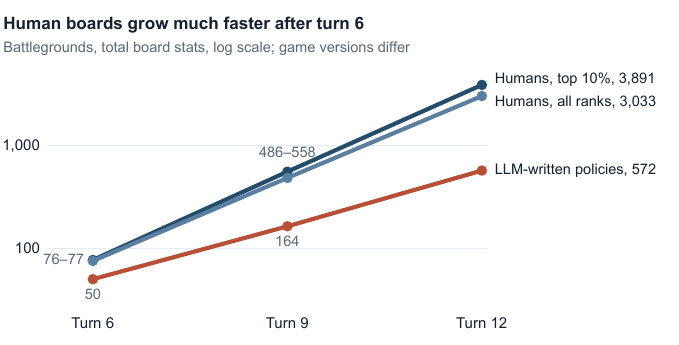}
  \caption{\textbf{Board growth of human players and LLM-written policies.} A rough reference only: the human records come from a different game version with other accounting rules (Table~\ref{tab:human_growth}).}
  \label{fig:human_growth}
\end{figure}

\paragraph{Base-H Design and Pairwise Results.}
For Base-H, we take all \textbf{16 frozen policies} from R1 and R2 (whose prompts, rule specs, and interfaces are verified byte-identical via SHA-256 digests, excluding R3 where the prompt changed) and evaluate each frozen policy independently against \textbf{seven identical heuristic bots} across \textbf{64 unseen random seeds} $\times$ 8 heroes (512 games per policy; 4,096 runs per cohort, reducing compute by \textbf{89.84\%} relative to the 40,320-game $8!$ lobby). Baseline controls confirm calibration: an All-Bot table scores exactly 4.500 across every seed block and a Random-Legal policy scores 1.014 ($16 \times 512 = 8{,}192$ policy runs plus $2 \times 512 = 1{,}024$ control runs, totaling \textbf{9,216 Base-H runs} with zero exceptions or truncations). For paired inference between any two policies, we compute the 8-hero block mean per seed $Y_s(\pi) = \frac{1}{8}\sum_{h=1}^8 (9 - p_{s,h}(\pi))$ and perform 10,000 block bootstraps over the 64 shared seeds. Across all $2\times\binom{8}{2}=56$ intra-cohort pairwise comparisons, 55 preserve direction; the sole swap (R1 \#6 Doubao 2.2 Turbo vs.\ \#7 MiniMax M4, raw 2.933 vs.\ 2.925; Base-H 2.559 vs.\ 2.672) has a 95\% paired CI of $[-0.346, 0.119]$ crossing zero.

\begin{figure}[!htbp]
  \centering
  \includegraphics[width=\textwidth]{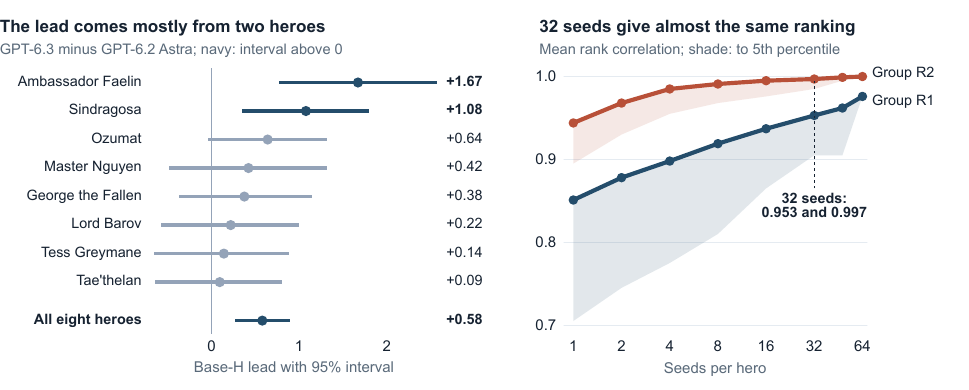}
  \caption{\textbf{How stable is Base-H?} Left: lead of the R1 champion over the R2 champion on each hero, with 95\% paired bootstrap intervals that are not adjusted for multiple tests. Right: with 32 seeds per hero (2,048 instead of 40,320 games), Base-H already gives nearly the same ranking as the original lobbies.}
  \label{fig:baseh_heroes}
\end{figure}

\paragraph{Champion Gap by Hero and Seed Budget.}
Decomposing the champion gap across heroes (Figure~\ref{fig:baseh_heroes}, left; full 16-policy heatmap in Figure~\ref{fig:baseh_standings}) shows positive point estimates for R1 GPT-6.3 Astra on all 8 heroes, with \textbf{Ambassador Faelin} ($+1.672$) and \textbf{Sindragosa} ($+1.078$) contributing roughly 59\% of the total advantage. At the very top of Base-H, R1 Astra (6.492) and R1 GPT-6.1 Sol (6.488) are statistically indistinguishable in mean score (gap $0.004$, CI $[-0.193, 0.199]$), again reflecting strategic divergence: Astra converts more 1st-place finishes (46.1\% vs.\ 39.1\%), whereas Sol secures more Top-4 finishes (86.5\% vs.\ 83.0\%). Finally, subsampling seeds without replacement (2,000 draws per budget; Figure~\ref{fig:baseh_heroes}, right) shows that just \textbf{32 seeds per hero} already yields mean $\rho = 0.953$ (5th percentile 0.905) in R1 and $0.997$ in R2.

\begin{figure}[!htbp]
  \centering
  \includegraphics[width=0.72\textwidth]{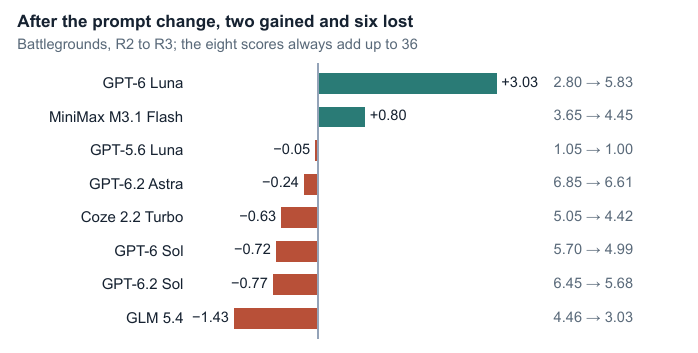}
  \caption{\textbf{\textit{Battlegrounds} scores before (R2) and after (R3) the prompt revision.} One development run each. Lobby scores always add up to 36, so a gain for one system is a loss for the others.}
  \label{fig:prompt_change}
\end{figure}

\paragraph{Schedule Length.}
In \textit{Honor of Kings}, leave-one-round-out checks across all $21\times 50 = 1{,}050$ paired rounds match the remaining 49 rounds 88.2\% of the time (926 agree, 101 tie, 23 reverse, all 23 concentrated in 4 close pairings). Letting $(a, b, c)$ denote rounds won 2--0, split 1--1, and lost 0--2, the exact probability that a random 10-round subset preserves the 50-round leader follows the multivariate hypergeometric distribution:
\begin{equation}
  \Pr(x > z) \;=\; \frac{\sum_{x+y+z=10,\; x>z} \binom{a}{x}\binom{b}{y}\binom{c}{z}}{\binom{50}{10}}.
  \label{eq:hypergeom}
\end{equation}
For the close 52--48 pairing (Doubao vs.\ MiniMax M4), a 10-round schedule preserves the leader only \textbf{48.08\%} of the time and reverses it \textbf{32.46\%} (Figure~\ref{fig:schedule}; Table~\ref{tab:hypergeom}). Retention climbs to 89.91\% at 66--34 (Astra vs.\ Carbon) and exceeds 99.5\% beyond 74--26 (reversal $<0.06\%$).

\begin{figure}[!htbp]
  \centering
  \includegraphics[width=0.72\textwidth]{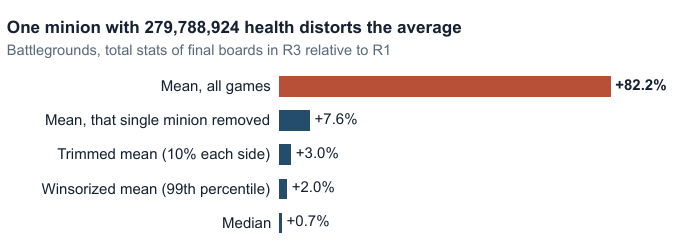}
  \caption{\textbf{One minion distorts the average.} Final-board stats in group R3 relative to group R1 under five summaries (Table~\ref{tab:robust_stats}).}
  \label{fig:extreme}
\end{figure}

\paragraph{Extreme Values and Selection Effects.}
\begin{enumerate}
  \item \textbf{Single-game heavy-tail distortion:} In R3 Game \#39,727, a combination of \textit{Tarecgosa's Blessing} and double \textit{Toughness} multiplied a single minion's health roughly $9\times$ per turn, reaching \textbf{279,788,924 HP} in the Turn~16 pre-combat snapshot (\texttt{last\_board}), accounting for \textbf{58.68\%} of total final-board minion health across all 322,560 R3 seats before hitting the 32-bit signed integer cap in combat. This single seat inflated the raw mean by $+867$, making R3 appear \textbf{$+82.2\%$} higher than R1 on raw mean while the median shifted only \textbf{$+0.7\%$}, the 10\% trimmed mean $+3.0\%$, and the P99 winsorized mean $+2.0\%$ (Figure~\ref{fig:extreme}; Table~\ref{tab:robust_stats}).
  \item \textbf{Survivorship bias:} Among seats still alive at Turn~15, R2 GPT-6 Luna shows a median total warband stats of 12,480, an artifact of conditioning on only 173/5,040 (\textbf{3.43\%}) extreme surviving games (vs.\ Astra's 945.5 median at 44.88\% survival). Once R3 Luna's survival rose to 32.32\%, its Turn~15 median normalized to 1,094.
  \item \textbf{Highlight-reel bias:} In R1 Game \#34,208, an extraordinary 917,675-attack minion highlight occurred in a match won by Qwen4 Max, which finished eighth overall. Curated replays illustrate mechanics, never typical skill.
\end{enumerate}

\clearpage
\section{MTG Commander, Hearthstone S1, and RTS Supplementary Logs}
\label{app:other}

\begin{table}[!htbp]
\centering
\caption{Complete 4-round development and execution logs for \textit{MTG Commander} (96 games total), documenting prompt-cache hit rates, code size, and millisecond runtime latency.}
\label{tab:edh_logs}
\resizebox{\textwidth}{!}{%
\begin{tabular}{c l r r r l r r r r r}
\toprule
\rowcolor{tblhead} \textbf{Round} & \textbf{Entrant System} & \textbf{Wins} & \textbf{Mean Pl.} & \textbf{Forf.} & \textbf{Commander} & \textbf{Cards $\Delta$} & \textbf{LOC} & \textbf{ms/step} & \textbf{Input Tok (Cache)} & \textbf{Output Tok} \\
\midrule
R1 & GPT-6.3 Astra & 17 & 1.75 & 0 & Doctor Doom & 0 & 914 & 1.16 & 52.73M (98.5\%) & 118.9K \\
\rowcolor{tblstripe} R1 & Gemini 4 Carbon (High) & 4 & 1.88 & 3 & Winota & 0 & 1,018 & 1.34 & 24.77M (98.0\%) & 228.9K \\
R1 & Claude Opus 5.5 & 3 & 2.00 & 0 & Aesi & 0 & 1,333 & 1.37 & 24.60M (95.2\%) & 275.7K \\
\rowcolor{tblstripe} R1 & DeepSeek V4 Pro 0813 & 0 & 2.38 & 2 & Chulane & 0 & 649 & 1.28 & 14.67M (97.8\%) & 164.9K \\
R2 & GPT-6.3 Astra & 14 & 1.58 & 0 & Doctor Doom & 4 & 1,125 & 1.59 & 24.97M (99.0\%) & 50.8K \\
\rowcolor{tblstripe} R2 & Gemini 4 Carbon (High) & 8 & 1.88 & 0 & Doctor Doom & 87 & 942 & 1.55 & 10.84M (97.0\%) & 133.2K \\
R2 & Claude Opus 5.5 & 1 & 2.08 & 0 & Aesi & 8 & 1,589 & 1.97 & 6.69M (96.8\%) & 107.1K \\
\rowcolor{tblstripe} R2 & DeepSeek V4 Pro 0813 & 1 & 2.08 & 1 & Chulane & 13 & 761 & 1.55 & 12.63M (97.6\%) & 128.7K \\
R3 & GPT-6.3 Astra & 11 & 1.88 & 0 & Doctor Doom & 39 & 1,407 & 3.24 & 24.93M (98.8\%) & 49.8K \\
\rowcolor{tblstripe} R3 & Claude Opus 5.5 & 7 & 1.75 & 0 & Aesi & 7 & 1,728 & 3.70 & 8.77M (95.7\%) & 85.9K \\
R3 & Gemini 4 Carbon (High) & 5 & 2.17 & 0 & Doctor Doom & 16 & 1,263 & 1.69 & 10.62M (96.7\%) & 120.7K \\
\rowcolor{tblstripe} R3 & DeepSeek V4 Pro 0813 & 1 & 2.42 & 0 & Doctor Doom & 98 & 603 & 1.60 & 11.22M (97.3\%) & 134.5K \\
R4 & GPT-6.3 Astra & 10 & 1.88 & 1 & Doctor Doom & 2 & 1,609 & 4.93 & 52.71M (98.9\%) & 84.2K \\
\rowcolor{tblstripe} R4 & Claude Opus 5.5 & 9 & 1.62 & 0 & Aesi & 4 & 1,768 & 5.38 & 7.16M (93.7\%) & 123.5K \\
R4 & Gemini 4 Carbon (High) & 3 & 2.42 & 1 & Doctor Doom & 13 & 1,966 & 5.64 & 12.59M (96.7\%) & 116.9K \\
\rowcolor{tblstripe} R4 & DeepSeek V4 Pro 0813 & 2 & 2.50 & 0 & Doctor Doom & 39 & 720 & 1.98 & 13.21M (97.5\%) & 162.3K \\
\bottomrule
\end{tabular}
}
\par\vspace{5pt}
\parbox{\textwidth}{\scriptsize\color{mutedgray}\textbf{Note:} Mean placements across four-player MTG Commander average $\approx 2.0$ rather than $2.5$ because 69.8\% of games conclude via simultaneous combo eliminations, assigning shared 2nd-place ties to all three non-winning seats.}
\end{table}

\begin{table}[!htbp]
\centering
\caption{\textit{Hearthstone} CN37 S1 exploratory trial win breakdown across all 4 fixed decks (60 games per deck per system; 840 games total).}
\label{tab:hs_decks}
\scriptsize
\setlength{\tabcolsep}{4pt}
\begin{tabularx}{\textwidth}{L{4.0cm} C{2.6cm} C{2.6cm} C{2.6cm} Y}
\toprule
\rowcolor{tblhead} \textbf{Entrant System} & \textbf{Pirate Warrior (/60)} & \textbf{Pure Paladin (/60)} & \textbf{Murloc Shaman (/60)} & \textbf{Quest Mage (/60)} \\
\midrule
GPT-6.3 Astra & 48 (80.0\%) & 51 (85.0\%) & 53 (88.3\%) & \textbf{42 (70.0\%)} \\
\rowcolor{tblstripe} Gemini 4 Carbon & 46 (76.7\%) & 42 (70.0\%) & 53 (88.3\%) & 29 (48.3\%) \\
DeepSeek V4.1 Flash (1214) & 37 (61.7\%) & 35 (58.3\%) & 35 (58.3\%) & 23 (38.3\%) \\
\rowcolor{tblstripe} Claude Fable 5.2 Max & 30 (50.0\%) & 31 (51.7\%) & 32 (53.3\%) & 18 (30.0\%) \\
MiniMax M4 & 32 (53.3\%) & 28 (46.7\%) & 27 (45.0\%) & \textbf{2 (3.3\%)} \\
\rowcolor{tblstripe} Claude Opus 5.5 & 29 (48.3\%) & 20 (33.3\%) & 25 (41.7\%) & 11 (18.3\%) \\
Doubao 2.2 Turbo & 18 (30.0\%) & 23 (38.3\%) & 11 (18.3\%) & 9 (15.0\%) \\
\midrule
\textbf{Overall Deck Mean} & \textbf{57.1\%} & \textbf{54.8\%} & \textbf{56.2\%} & \textbf{31.9\%} \\
\bottomrule
\end{tabularx}
\par\vspace{5pt}
\parbox{\textwidth}{\scriptsize\color{mutedgray}\textbf{Notes:} A separate 160-game \textbf{CN37 R12 protocol baseline} (comprising baseline verification and sealing dry-runs) was executed prior to S1 and is excluded from the 840-game trial standings. Gemini 4 Carbon recorded one timeout forfeiture in S1. In \textit{Warcraft III} (68 verified games), GPT-6.3 Astra, Claude Opus 5.5, Kimi K3.1 Pro, DeepSeek V4 Pro 0813, GLM 5.3, and MiniMax M3 all selected \textbf{Human} (6/9), while Claude Fable 5.2, Qwen4 Max, and Gemini 4 Carbon selected \textbf{Orc} (3/9), with 0 Undead and 0 Night Elf. In \textit{StarCraft II}, map-specific draws were 23/90 (25.6\%) on \texttt{LastFantasyAIE}, 14/90 (15.6\%) on \texttt{PersephoneAIE}, and 12/90 (13.3\%) on \texttt{PylonAIE}.}
\end{table}

\end{document}